\documentclass[10pt]{article}
\usepackage{mannas-report}

\title{Sphota-240M Technical Report}
\author{Mannas AI}
\hypersetup{pdftitle={Sphota-240M Technical Report}}

\begin{document}

% =============================================================== title page
\thispagestyle{empty}
\begingroup
\sffamily\raggedright
\vspace*{-0.4cm}
\includegraphics[height=2.1cm]{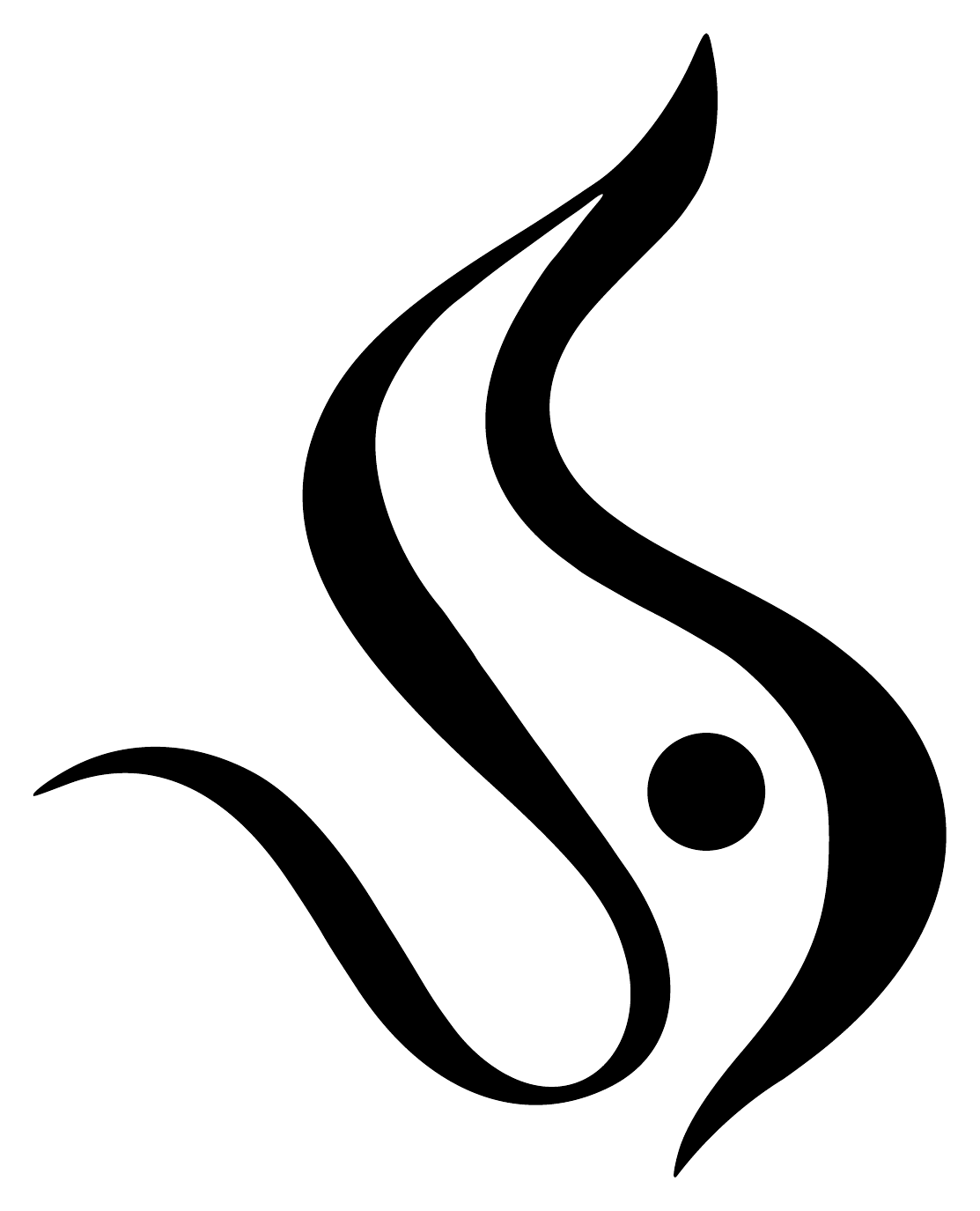}\par
\vspace{0.9cm}
{\fontsize{22}{29}\selectfont\bfseries\color{mInk}
Sphota-240M Technical Report\par}
\vspace{0.3cm}
{\fontsize{14}{19}\selectfont\bfseries\color{mSage}
Meaning-First Language Modelling at Sub-Billion Scale\par}
\vspace{0.45cm}
{\color{mLime}\rule{3.2cm}{4pt}}\par
\vspace{0.9cm}
\includegraphics[height=0.5cm]{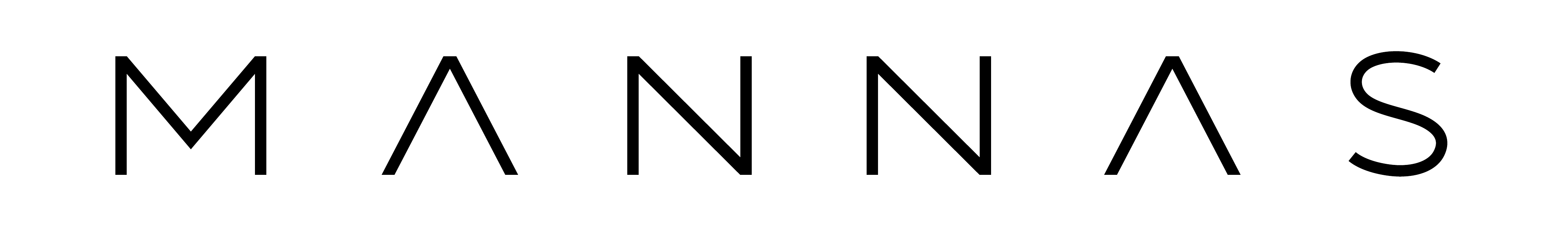}\par
\endgroup
\vspace{1.1cm}

\begin{tcolorbox}[mannas,arc=5pt,left=16pt,right=16pt,top=10pt,bottom=12pt,fontupper=\small]
{\sffamily\Large\bfseries\color{mForest}Abstract}\par
\vspace{0.6em}
\setlength{\parskip}{0.45em}
We present \sphota, a 240-million-parameter language model built on the premise that meaning should be
maintained as an explicit, evolving computational state rather than left as a by-product of the token
sequence that expresses it. The model is pretrained and mid-trained on roughly 2T tokens, extended from a 2K
to a 48K-token context window, and post-trained with supervised fine-tuning on a structured reasoning
curriculum, two stages of reinforcement learning with verifiable rewards, and a safety-alignment stage.

Across 16 standard benchmarks \sphota averages \textbf{54.82}, the highest of the seven sub-billion-parameter
models we evaluate and 4.01 points above LFM2-700M, a model with 2.9$\times$ as many parameters. It leads all
four IFEval measures (79.1 prompt-level strict) while using a fraction of the training tokens reported for
its closest competitors (2T, against 6--36T), and it needs the least arithmetic per request and the lowest
peak memory at 32K context in our comparison. The same backbone adapts to narrow tasks from small
fine-tuning sets. Sphota Decision models match CLM-8B and Jev on T-Rex survival using only a CPU, a chess
checkpoint plays at about 3,017 Elo on a Stockfish-calibrated scale, and a poker checkpoint reaches 91.03\%
action accuracy on PokerBench.

We describe the data, training recipe, long-context extension and post-training---including a detailed
account of reward exploitation in instruction-following reinforcement learning and the interventions that
contained it---together with evaluation, efficiency, downstream-adaptation and safety results, and our
plans for scaling the architecture to 600M and 1B parameters.
\end{tcolorbox}

\newpage
% =============================================================== contents
\thispagestyle{plain}
\makeatletter\reporttoc\makeatother
\newpage

% =============================================================== body
% ============================================================================
\section{Introduction and contributions}\label{sec:intro}
% ============================================================================

\begin{figure}[t]
  \centering
  \includegraphics[width=\linewidth]{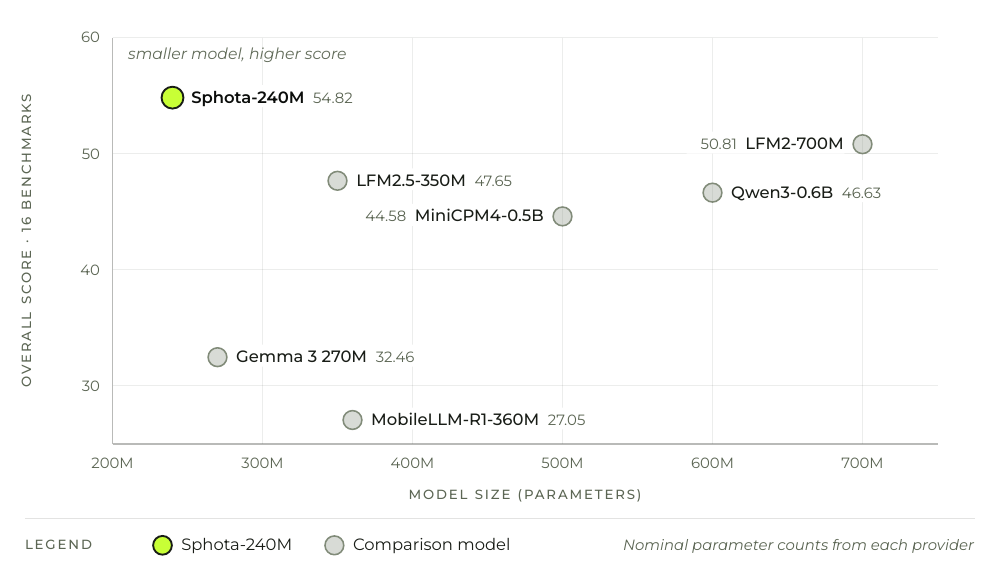}
  \caption{Overall score across 16 benchmarks against model size for seven sub-billion-parameter models. \sphota,
  the smallest model, reaches the highest score, ahead of models with up to 2.9$\times$ as many parameters.
  Parameter counts are the nominal sizes reported by each provider.}
  \label{fig:efficiency}
\end{figure}

We introduce \sphota, a 240-million-parameter foundation model built on the premise that meaning should be maintained as an explicit, evolving computational state, rather than
left as a transient by-product of the token sequence that expresses it. Despite its small footprint and a
modest training budget of roughly 2 trillion tokens, Sphota achieves the highest aggregate performance among
sub-billion-parameter models in our evaluation suite---reaching 54.82 across 16 benchmarks and outperforming
larger and more heavily trained systems, including LFM2-700M~\cite{liquidndlfm2700m} (50.81),
LFM2.5-350M~\cite{liquidndlfm25350m} (47.65), Qwen3-600M~\cite{yang2025qwen3} (46.63) and
MiniCPM4-500M~\cite{openbmbndminicpm405b} (44.58); see \cref{fig:efficiency}.

The model serves two purposes. First, it is a small-scale test of whether the architectural changes behind
Sphota deliver the efficiency they promise, and the reference point for scaling the architecture further
(\cref{sec:future}). Second, it targets settings where large models are impractical, such as on-device inference,
low-latency responses, and serving many concurrent users on limited hardware. Because it requires far less
compute, cost and memory per user, it is cheaper to run and can reach more people and organisations.

The architecture also adapts well to narrow tasks. After fine-tuning on small task-specific datasets, Sphota
models outperform both much larger general-purpose models used zero-shot and specialist models trained for the
task. Sphota's System-1 models combine real-time CPU inference with affordable full-model adaptation. The 240M
model matches CLM-8B~\cite{kwok2026contrastive} and Jev~\cite{typesafendmodels} on T-Rex survival using only a
CPU, exceeds published CLM-8B hard-negative accuracy by 15.1 points after end-to-end training, and supports
task-specific full-model fine-tuning in about an hour on one GPU. A chess checkpoint plays at about 3,017 Elo
on a Stockfish~\cite{stockfishndstockfish}-calibrated scale, above the ChessBench~\cite{ruoss2024amortized}
models trained only on chess (about 2,851 for the strongest). A poker checkpoint reaches 91.03\% action
accuracy on PokerBench~\cite{zhuang2025pokerbench}, against 72.14\% for GPT~6.1~Sol~\cite{openai2026gpt61}
(\cref{sec:adaptation}). In practice, a small fine-tuned Sphota model can stand in for a far larger
general-purpose model at a fraction of the cost and latency.

\subsection*{Contributions}\label{sec:contributions}

\begin{enumerate}
  \item \lead{Quality at small scale.} \sphota averages 54.82 across 16 standard benchmarks, the highest of the
  seven models under 1B parameters we compare. That is 4.01 points above LFM2-700M, a model with
  \textbf{2.9$\times$} as many parameters, and Sphota has the best score on 7 of the 16 tasks (\cref{sec:results}).
  \item \lead{Instruction following.} Sphota leads all four IFEval~\cite{zhou2023instructionfol} measures, at
  79.1 prompt-level strict against 71.7 for the next model, LFM2.5-350M (\cref{sec:results}). It also averages
  36.0 across the four IFBench~\cite{pyatkin2025generalizing} measures (\cref{tab:detailed}).
  \item \lead{Training efficiency.} \sphota uses about 2T supervised target tokens for pretraining and
  mid-training, compared with reported budgets of 19T for LFM2.5-230M~\cite{liquidndlfm25230m}, 6T for
  Gemma~3~270M~\cite{googlendgemma}, and 28T for LFM2.5-350M~\cite{liquidndlfm25350m}.
  \item \lead{Task adaptation.} The same backbone, fine-tuned on small task-specific sets, achieves strong results
  on System-1 tasks, chess, poker and text-to-CAD (\cref{sec:adaptation}).
\end{enumerate}

% ============================================================================
\section{Model overview and experimental setup}\label{sec:overview}
% ============================================================================

\begin{table}[h]
  \centering\small\stripes
  \begin{tabularx}{\linewidth}{@{}L{3.6cm}Y@{}}
    \toprule
    \hd{Property} & \hd{Value} \\
    \midrule
    Parameters & 240.8M, with 38.6M in token embeddings (shared between input and output) and 202.2M non-embedding \\
    Native context window & 48K tokens, extended from 2K (\cref{sec:stages}) \\
    Interface & Text in, text out, in a plain User/Assistant turn format with multi-turn support. There is no
      separate system role, so a system prompt is placed before the first user turn \\
    Tokenizer & GPT-2 byte-level BPE~\cite{radford2019language}, 50,257 tokens (embedding table padded to 50,304) \\
    Precision & BF16 mixed precision with FP32 master weights for training, and BF16 for evaluation and serving \\
    Training tokens & 2T for pretraining and mid-training \quad·\quad 5B for context extension \quad·\quad
      1.76B for supervised fine-tuning \\
    Evaluated checkpoint & Post-RL, after 2,200 updates across two RL stages \\
    \bottomrule
  \end{tabularx}
  \caption{\sphota at a glance.}
  \label{tab:glance}
\end{table}

\subsection{Checkpoint variants}\label{sec:variants}

\begin{itemize}
  \item \lead{Sphota-240M base.} Pretraining, mid-training and context extension to 48K tokens.
  \item \lead{Sphota-240M instruct.} The base model after post-training.
  \item \lead{Sphota Decision 124M.} A System-1 model derived from the S-field of \sphota, with small
  task-specific output heads for decision tasks (\cref{sec:decision}).
  \item \lead{Sphota Decision 240M.} A System-1 model built on the full \sphota backbone, with small
  task-specific output heads for decision tasks (\cref{sec:decision}).
\end{itemize}

\subsection{Training stages}\label{sec:stages}

\begin{figure}[h]
  \centering
  \includegraphics[width=\linewidth]{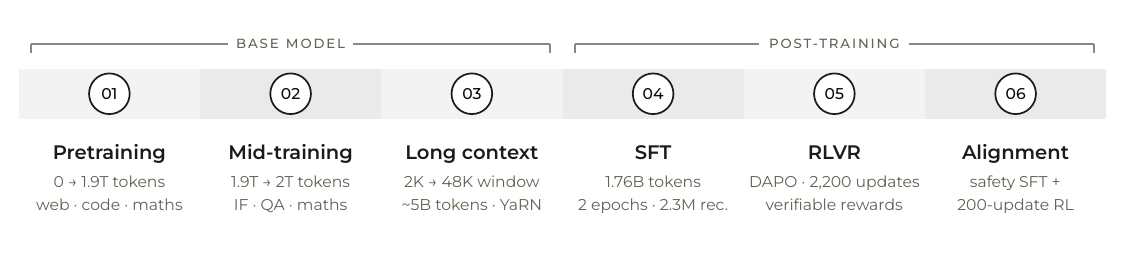}
  \caption{Training stages of \sphota, from pretraining to alignment.}
  \label{fig:stages}
\end{figure}

The learning rate stays at $4\times10^{-4}$ until 1.8T tokens and then falls linearly to zero at 2T, so the
decay covers the last 100B tokens of pretraining and all of mid-training.

\lead{Pretraining (0 to 1.9T tokens).} Trained from scratch in two phases. Phase 1 runs to about 698B tokens on
web text (85\%), code (10\%) and maths (5\%). Phase 2 runs to 1.9T with more maths and some reasoning data, with
web 82\%, maths 10\%, and code, reasoning and others 8\%.

\lead{Mid-training (1.9T to 2T tokens).} A mix weighted towards instruction following, question answering and
maths, with general 42\%, instruction following and question answering 23\%, maths 15\%, academic 10\%, code 10\%.

\lead{Context extension (about 5B tokens).} Five stages of about 1B tokens each, at input lengths of 4K, 8K,
16K, 32K and 48K tokens. Inputs longer than 2K tokens use rescaled position encodings; shorter inputs are
processed exactly as before. About 30\% of tokens come from full-length inputs drawn from high-quality web text.

\lead{Supervised fine-tuning (1.76B tokens).} Two epochs, each on a different set of conversations, totalling
2.3 million unique records, with prompts of up to 48K tokens and answers of up to 2K tokens. Multi-turn
conversations are trained one assistant turn at a time.

\lead{Reinforcement learning.} DAPO-style~\cite{yu2025dapo} policy optimisation, sampling 16 responses for each
of 64 prompts per update, with responses capped at 1,024 tokens. A general stage of 2,000 updates trains
instruction following, grade-school maths and multiple-choice question answering; a second stage of 200 updates
consolidates the policy across task formats (\cref{sec:rl}).

\subsection{Deciding on the learning-rate schedule}\label{sec:lr}

We used cosine learning-rate decay~\cite{loshchilov2016sgdr} for the shorter runs that established the
training recipe and architecture. These experiments had a fixed training budget, so we could set the decay
horizon in advance and compare candidates after completing the schedule.

For longer runs, we use Warmup-Stable-Decay (WSD~\cite{hu2024minicpm}), introduced in MiniCPM. After warmup,
WSD holds the learning rate constant during a stable phase and leaves the start of annealing flexible. We
branch from checkpoints at different points in that phase, anneal each branch, and compare the resulting models
while continuing the main run at the stable learning rate. This lets us test when to begin annealing and create
multiple branches from one shared training run, reusing the training before each branch point
(\cref{app:lr}).

\subsection{Comparison models}\label{sec:comparison}

We compare against six other openly available best performing models under 1B parameters, namely LFM2 (700M, Liquid AI), LFM2.5 (350M,
Liquid AI), MiniCPM4 (500M, ModelBest\,/\,OpenBMB), Qwen3 (600M, Alibaba)\footnote{We also initially evaluated
Qwen3.5-0.8B, Qwen's latest sub-billion-parameter generative model, which supports both text and vision. Its
language backbone performed below Qwen3-0.6B on our text-only evaluation suite, so we retain Qwen3-0.6B as the
Qwen comparison model.}, Gemma~3 (270M, Google)~\cite{googlendgemma} and MobileLLM-R1 (360M,
Meta)~\cite{zhao2025mobilellmr1}.

All six were run in our own harness, lm-eval~\cite{gao2024language} 0.4.13 (0.4.12 for LFM2-700M) on
vLLM~\cite{kwon2023efficient} in BF16, using each provider's instruct or post-trained checkpoint at a pinned
revision. Each model uses its own chat template, greedy decoding, thinking modes off, a 2,048-token context and
up to 1,024 generated tokens. GSM8K~\cite{cobbe2021training} uses five examples in the prompt; every other task
is zero-shot.

% ============================================================================
\section{Data and training}\label{sec:data}
% ============================================================================

\sphota was trained on two trillion tokens through two pretraining phases and a final mid-training stage. The
curriculum first emphasises broad language coverage, then increases mathematical and reasoning content, and
finally introduces a larger share of instruction-following and question-answering data.

\subsection{Data composition}\label{sec:composition}

\begin{figure}[h]
  \centering
  \includegraphics[width=\linewidth]{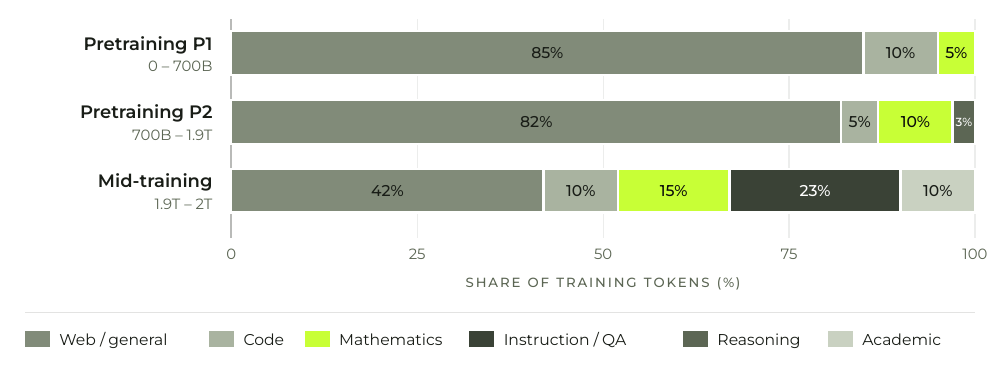}
  \caption{Training data composition across pretraining and mid-training, as a share of supervised target
  tokens. The mathematics share doubles in phase 2 and rises again in mid-training.}
  \label{fig:data-mix}
\end{figure}

The training corpus combines web text, synthetic text, code, mathematics, reasoning examples, academic text, and
instruction-following and question-answering collections. Their relative contributions change across the three
stages (\cref{fig:data-mix}).

Phase 1 establishes broad coverage across language, code and mathematics. Phase 2 doubles the mathematical share
and introduces specialised reasoning data while retaining substantial general-text coverage. Mid-training shifts
more of the allocation towards instruction following, question answering and mathematical problem solving, while
continuing to expose the model to general, academic and code data (\cref{tab:components}).

\begin{table}[h]
  \centering\small\stripes
  \begin{tabularx}{\linewidth}{@{}L{4.2cm}Yc@{}}
    \toprule
    \hd{Component} & \hd{Content and role} & \hd{Stage} \\
    \midrule
    General web and synthetic text & Quality-selected web text and synthetic reformulations supporting broad
      language and knowledge coverage & P1, P2, mid \\
    Question answering & Diverse question--answer examples, supplemented with additional instruction-oriented QA
      during mid-training & P1, P2, mid \\
    Code & Web-derived programming content, supplemented with synthetic programming questions and solutions during
      mid-training & P1, P2, mid \\
    Mathematics & Mathematical exposition, textbooks and quality-selected mathematical examples, supplemented with
      synthetic problems, worked solutions, instruction-style examples and reasoning summaries during mid-training
      & P1, P2, mid \\
    Specialised reasoning & Reasoning-oriented text and question--answer examples & P2 \\
    General instruction & Examples covering a broad range of instruction-following tasks & Mid \\
    Academic and encyclopedic text & Scientific papers and encyclopedic articles & Mid \\
    Internal curricula & Internally prepared dialogue and task-oriented curriculum examples & Mid \\
    \bottomrule
  \end{tabularx}
  \caption{Content components used across the training curriculum.}
  \label{tab:components}
\end{table}

Mid-training combines continued general-language exposure with instruction-oriented examples, mathematical
problem solving, academic text and programming tasks. These examples are incorporated into the ongoing
language-model training mixture; the subsequent supervised fine-tuning procedure is described separately in
\cref{sec:post}.

\subsection{Data preparation and sampling}\label{sec:prep}

We cleaned and prepared over 10.2T tokens of data sampled from various sources, including the web and other
licensed or proprietary datasets. Each dataset was organised into domain and knowledge specific categories
using the labelled metadata and a data-clustering pipeline we created.

The corpus was then tokenised using the GPT-2 byte-level BPE tokenizer~\cite{radford2019language} and organised
into source-specific, length-indexed shards. Source identities were retained after tokenisation so that sampling
could be controlled throughout training.

\subsection{Filtering and deduplication}\label{sec:filtering}

We first filtered all the major datasets with heuristic filters (text length, repetition detection, histogram
filtering) and content-specific filters for code and maths datasets, and ran a lightweight text and maths
classifier to separate high-quality educational content into its own subset (\cref{tab:filters}).

\begin{table}[h]
  \centering\small
  \newcommand{\fgroup}[1]{\multicolumn{2}{@{}l}{\footnotesize\color{mMuted}#1}}%
  \newcommand{\fitem}{\hspace*{1.2em}}%
  \begin{tabular}{@{}ll@{}}
    \toprule
    \hd{Criterion} & \hd{Threshold} \\
    \midrule
    \fgroup{TEXT LENGTH} \\
    \fitem Words per document & min 250, max 200K \\
    \fitem Longest word & max 200 characters \\
    \fgroup{REPETITION DETECTION} \\
    \fitem Fraction of repeated lines & max 0.35 \\
    \fitem Fraction of repeated paragraphs & max 0.5 \\
    \fitem Top 4-gram repetition ratio & max 0.2 \\
    \fgroup{HISTOGRAM} \\
    \fitem Character distribution & threshold 0.75 \\
    \bottomrule
  \end{tabular}
  \caption{Text-length, repetition and histogram filters used during data preparation.}
  \label{tab:filters}
\end{table}

We started with 18T tokens; filtering removed roughly 4T, leaving 14T tokens of cleaned, high-quality data. We
then ran within-source exact deduplication, followed by exact and fuzzy deduplication across sources, and a
stage of semantic deduplication for datasets within the same domain. Deduplication removed 3.8T tokens,
primarily from web and maths datasets, leaving 10.2T tokens in the end.

Before continuation runs, capacity audits checked whether the remaining data could support the requested
sampling allocation across distributed workers. Selected sources could be revisited after their remaining data
was exhausted. These permissions preserved their intended contribution when the training budget exceeded their
available one-pass capacity. Repeated exposures are included in the reported token budgets.

Repetition was tracked independently for each distributed rank and source. Permissions
did not impose a uniform repetition multiplier. A pool was revisited as needed after exhaustion, while its
sampling weight continued to determine its expected contribution.

\subsection{Contamination controls}\label{sec:contamination}

We performed exact and MinHash-based~\cite{broder1997resemblance} deduplication of all training documents against
every evaluation set reported in this document, dropping all documents with high Jaccard similarity ($>0.7$)
from the training set.

\subsection{Training progression}\label{sec:progression}

Training used a WSD learning-rate schedule~\cite{hu2024minicpm}. After an initial warmup, the learning rate
remained stable at its peak of $4\times10^{-4}$ until 1.8T tokens and then decreased linearly to zero at 2T. The
decay therefore covered the final 100B tokens of phase 2 and the 100B tokens of the mid-training stage.
Mid-training continued the existing schedule without restarting warmup (\cref{tab:pretrain-hparams}).

\begin{table}[h]
  \centering\small\stripes
  \begin{tabular}{@{}ll@{}}
    \toprule
    \hd{Setting} & \hd{Value} \\
    \midrule
    Effective batch & 1,966,080 tokens per optimiser update \\
    Warmup & 3,932,160,000 tokens, equivalent to 2,000 updates \\
    Peak learning rate & $4\times10^{-4}$ \\
    Stable phase & After warmup through 1.8T tokens \\
    LR decay & Linear from 1.8T to 2T, with a zero endpoint \\
    Optimiser & Fused AdamW~\cite{loshchilov2017decoupled} \\
    AdamW betas & $\beta_1=0.9$, $\beta_2=0.95$ \\
    AdamW epsilon & $10^{-8}$ \\
    Weight decay & 0.1 \\
    Gradient clipping & Global norm threshold 1.0 \\
    Training precision & BF16 mixed precision \\
    \bottomrule
  \end{tabular}
  \caption{Main pretraining and mid-training settings. The global learning-rate clock and effective
  target-token batch continue across phase boundaries.}
  \label{tab:pretrain-hparams}
\end{table}

The effective token batch was held constant across changes in GPU count by adjusting gradient accumulation.
Checkpoints also retained distributed data-consumption state. Training used NVIDIA H200~\cite{nvidiandnvidia}
GPUs, BF16 mixed precision and the AdamW optimiser~\cite{loshchilov2017decoupled}. The P1 portion used 48 GPUs,
the P2 continuation used 24 GPUs, and mid-training used 48 GPUs. Context extension is described separately in
\cref{sec:long-context}; supervised fine-tuning and reinforcement learning are described in \cref{sec:post}.

\begin{figure}[h]
  \centering
  \includegraphics[width=\linewidth]{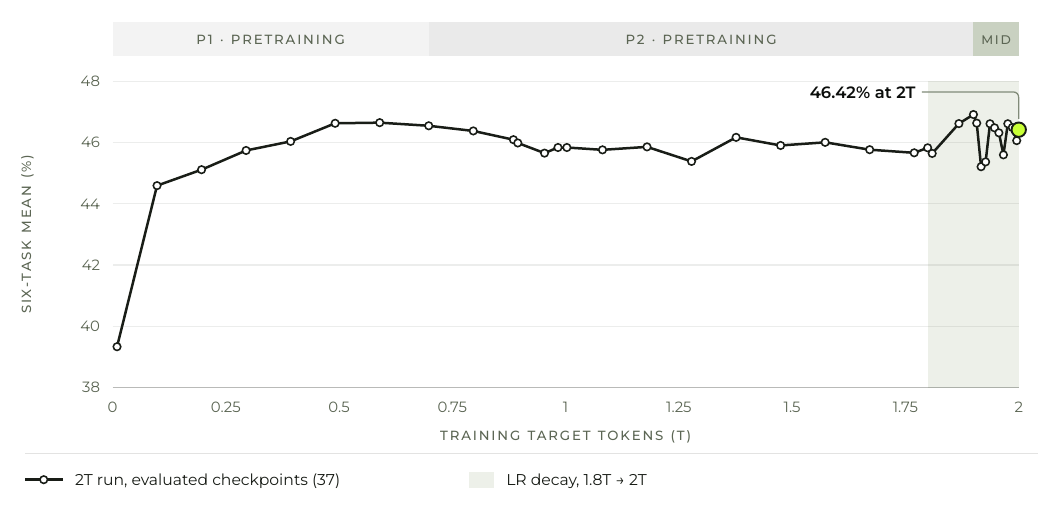}
  \caption{Six-task performance of \sphota throughout training. Scores are the unweighted mean of
  length-normalised accuracy on ARC-Challenge~\cite{clark2018think}, ARC-Easy, HellaSwag~\cite{zellers2019hellaswag},
  OpenBookQA~\cite{mihaylov2018can} and PIQA~\cite{bisk2019piqa}, and standard accuracy on
  WinoGrande~\cite{sakaguchi2019winogrande}. The upper strip identifies pretraining phases P1 and P2 and the
  final mid-training stage; shading marks learning-rate decay from 1.8T to 2T. Each point is an evaluated
  checkpoint. No zero-token score is estimated.}
  \label{fig:progression}
\end{figure}

\subsection{Resource accounting}\label{sec:resources}

Pretraining and mid-training consumed approximately \textbf{3,770 NVIDIA H200 GPU-hours}. The allocation
intervals attributable to the selected checkpoint lineage totalled 122 hours, including recorded initialisation
and startup retries. Training spanned \textbf{5.1 calendar days}, including checks (\cref{tab:resources}).

\begin{table}[h]
  \centering\small\stripes
  \begin{tabular}{@{}lcccr@{}}
    \toprule
    \hd{Stage} & \hd{Global target-token range} & \hd{H200 GPUs} & \hd{Attributed allocation time} & \hd{GPU-hours} \\
    \midrule
    P1 & 0--700B & 48 & 30h 14m & 1,451.38 \\
    P2 & 700B--1.9T & 24 & 87h 07m & 2,090.86 \\
    Mid-training & 1.9T--2T & 48 & 4h 49m & 231.20 \\
    \midrule
    \textbf{Total} & 0--2T & --- & 122h 10m & \textbf{3,773.44} \\
    \bottomrule
  \end{tabular}
  \caption{Allocated GPU resources attributable to the 2T checkpoint lineage. This accounting excludes context
  extension, supervised fine-tuning, reinforcement learning, evaluation and separate low-learning-rate runs.}
  \label{tab:resources}
\end{table}

\subsection{Training observations}\label{sec:observations}

We examined performance during learning-rate decay, when scaling data from 1T to 2T, and after applying
supervised fine-tuning. These comparisons use the same 240M model and the $4\times10^{-4}$ peak learning rate.

The six-task mean summarises commonsense reasoning and science QA across ARC-Easy, ARC-Challenge, HellaSwag,
OpenBookQA, PIQA and WinoGrande. RULER~\cite{hsieh2024ruler} tests retrieval, variable tracking and contextual
QA; LongBench~\cite{bai2023longbench} covers long-context understanding. MMLU~\cite{hendrycks2020measuring},
SciQ~\cite{welbl2017crowdsourcing} and GPQA~\cite{rein2023gpqa} assess knowledge and reasoning;
BoolQ~\cite{clark2019boolq} and COPA~\cite{roemmele2011choice} assess comprehension and causal reasoning.
LAMBADA~\cite{paperno2016lambada} measures contextual word prediction, GSM8K arithmetic,
MBPP~\cite{austin2021program} programming, and IFEval instruction following.

\begin{table}[h]
  \centering\small
  \begin{minipage}[c]{0.47\linewidth}\centering\stripes
    \begin{tabular}{@{}lr@{}}
      \toprule
      \hd{Benchmark} & \hd{Relative change} \\
      \midrule
      Six-task mean & +0.8\% \\
      RULER mean & +17.1\% \\
      LongBench mean & +20.5\% \\
      LAMBADA accuracy & +14.0\% \\
      LAMBADA perplexity \down & $-$20.1\% \\
      \bottomrule
    \end{tabular}
    \captionof{table}{Relative changes during learning-rate decay, from 900B to 1T target tokens.}
    \label{tab:decay}
  \end{minipage}\hfill
  \begin{minipage}[c]{0.47\linewidth}\centering\stripes
    \begin{tabular}{@{}lr@{}}
      \toprule
      \hd{Benchmark} & \hd{Relative change} \\
      \midrule
      Six-task mean & +1.2\% \\
      RULER mean & +2.3\% \\
      LongBench mean & +12.3\% \\
      BoolQ & +33.4\% \\
      COPA & +9.7\% \\
      MMLU & $-$2.9\% \\
      SciQ accuracy & $-$1.3\% \\
      LAMBADA perplexity \down & $-$13.1\% \\
      \bottomrule
    \end{tabular}
    \captionof{table}{Relative changes when extending training from 1T to 2T target tokens.}
    \label{tab:extend}
  \end{minipage}
\end{table}

\subsubsection{Performance during learning-rate decay}\label{sec:obs-decay}

The nominal 1T schedule maintained a stable learning rate until 900B target tokens, followed by linear decay
towards zero at 1T. To examine performance during this interval, we compared checkpoints at 900B and 1T using
matching evaluation settings (\cref{tab:decay}).

The improvements during the decay and mid-training suggest that late-stage training helps maximise the
capabilities developed during the stable phase. A plausible explanation is that smaller learning-rate updates
allow the model to refine its predictions and reduce optimisation fluctuations, consistent with previous
analyses of WSD schedules~\cite{hu2024minicpm}. The stronger relative improvements on RULER and LongBench
suggest benefits for retrieving and using contextual information, while the smaller six-task improvement
indicates a more limited change in aggregate commonsense performance.

\subsubsection{Extending training to 2T}\label{sec:obs-2t}

The 2T continuation resumed from a checkpoint preceding the original 1T decay, preserving model and optimiser
state. Its stable phase was extended to 1.8T, followed by linear decay to zero at 2T (\cref{tab:extend}).

Longer training provides additional opportunities to learn new information and optimise. The improvements on
comprehension and long-context benchmarks are consistent with the model becoming better at applying this
information across different contexts. However, the small six-task improvement and declines on MMLU and SciQ
show that additional training does not produce a uniform increase in measured knowledge or reasoning ability.
The observed benefits are task-specific. Some capabilities continue to improve with additional exposure, while
others show limited gains under the selected training mixture and schedule.

\subsubsection{Results after supervised fine-tuning}\label{sec:obs-sft}

Both checkpoints underwent the same SFT approach, described in \cref{sec:post} (\cref{tab:sft-1t-2t}). The 2T
model's advantage after SFT is consistent with an interaction between capabilities developed during
pretraining and the task structure supplied by supervised examples. Longer pretraining may strengthen the
representations and problem-solving patterns available to the model, while SFT teaches it how to interpret
instructions, organise a response and express an answer in the required form. This can make the benefits of
additional pretraining more apparent on structured generation tasks, and is related to the hypothesis that
instruction tuning helps expose capabilities acquired during pretraining~\cite{zhou2023lima}.

\begin{table}[h]
  \centering\small\stripes
  \begin{tabular}{@{}lccc@{}}
    \toprule
    \hd{Benchmark} & \hd{1T + SFT} & \hd{2T + SFT} & \hd{Change (pp)} \\
    \midrule
    Six-task mean & 50.09 & \best{50.78} & +0.69 \\
    GSM8K strict & 14.94 & \best{24.87} & +9.93 \\
    GSM8K flexible & 15.24 & \best{25.40} & +10.16 \\
    MBPP pass@1 & 1.40 & \best{6.60} & +5.20 \\
    MMLU & \best{35.51} & 35.14 & $-$0.37 \\
    GPQA Diamond (within noise) & \best{30.30} & 25.25 & $-$5.05 \\
    SciQ normalised & \best{92.70} & 90.50 & $-$2.20 \\
    IFEval prompt strict & 53.60 & \best{54.53} & +0.92 \\
    IFEval instruction strict & \best{66.07} & 64.27 & $-$1.80 \\
    \bottomrule
  \end{tabular}
  \caption{Benchmark performance after applying the same supervised fine-tuning approach to the 1T and 2T
  checkpoints.}
  \label{tab:sft-1t-2t}
\end{table}

% ============================================================================
\section{Long context}\label{sec:long-context}
% ============================================================================

Sphota supports an input context window of 49,152 tokens, extended from an initial training length of 2,048
tokens. Extension proceeded after mid-training through five successive stages of 4K, 8K, 16K, 32K and 48K. The
architecture remained unchanged throughout, retaining 240 million parameters. Since 48K is not comparable to other
models that currently support a context window of up to 32K, we report all results at 32K for a fair comparison.

Each stage used approximately one billion additional supervised target tokens, bringing the total
context-extension budget to approximately five billion. To preserve existing capabilities, 70\% of the
configured sampling allocation retained the original short-context sequence-length. The remaining
30\% was divided equally among the longer lengths introduced so far. Short-context replay preserved the parent
checkpoint's original source mixture.

We used tiered YaRN~\cite{peng2023yarn} scaling, with extension factors of 2, 4, 8, 16 and 24 relative to the
original 2K window. Short inputs retained their original positional encoding. At each stage, the learning rate
warmed up over 10 million target tokens to a peak of $10^{-5}$, followed by cosine decay to $10^{-6}$.

The extended checkpoint subsequently underwent supervised fine-tuning and reinforcement learning. Unless
otherwise stated, the comparative results below refer to the selected post-trained checkpoint.

\subsection{Retention of short-context performance}\label{sec:retention}

We measured retention using matched pretrained checkpoints immediately before and after context extension,
separating the effects of extension from those of subsequent SFT and RL (\cref{tab:retention}).

\begin{table}[h]
  \centering\small\stripes
  \begin{tabular}{@{}lcc@{}}
    \toprule
    \hd{Metric evaluated at 2K} & \hd{Before extension} & \hd{After extension to 32K} \\
    \midrule
    Six-task average \up & 46.44 & 46.20 \\
    RULER \up & 75.60 & 75.76 \\
    LongBench, English and code \up & 15.71 & 15.40 \\
    LAMBADA accuracy \up & 37.78 & 37.63 \\
    LAMBADA perplexity \down & 24.00 & 23.57 \\
    WikiText~\cite{merity2016pointer} word perplexity \down & 31.11 & 32.29 \\
    \bottomrule
  \end{tabular}
  \caption{Short-context performance before and after extension from 2K to 32K, evaluated at 2K. The six-task
  average covers HellaSwag, ARC-Easy, ARC-Challenge, OpenBookQA, PIQA and WinoGrande, using normalised accuracy
  where available and accuracy otherwise.}
  \label{tab:retention}
\end{table}

The extended model retained approximately 99.5\% of its original six-task average, a decrease of only 0.24
percentage points. Short-input RULER improved slightly, while LongBench and LAMBADA accuracy remained close to
their starting values. Retention was not uniform across every metric, as WikiText word perplexity increased by
approximately 3.8\%.

The selected post-trained checkpoint achieved a six-task average of 50.67\%. Repeating these short tasks with the
input cap configured at 32K produced the same aggregate score. This confirms that enabling the extended window
preserves performance on the short prompts in these tasks; it is a separate measurement from accuracy on inputs
that actually occupy the full window.

The recipe was designed to limit interference with existing capabilities. Short sequences continued to receive
most of the sampling allocation and retained their original positional encoding. Longer inputs were introduced
progressively, using a low continuation learning rate, while decoder positional encoding remained unchanged.
These choices are consistent with the observed retention.

\subsection{Performance at longer context lengths}\label{sec:longer}

We evaluated Sphota against seven comparison models using greedy generation with KV caching and no additional
evaluation-time positional scaling. RULER scores average over all 13 tasks; LongBench scores average 16 English
and code tasks, excluding Chinese tasks. Models used their native tokenizers and applicable prompt formats;
Qwen3 thinking was disabled. RULER prompts were evaluated without truncating required evidence. QA examples
whose required documents exceeded the requested input budget were excluded, with their counts recorded.
Oversized LongBench inputs used middle truncation.

\begin{table}[h]
  \centering\small\stripes
  \begin{tabular}{@{}lccccc@{}}
    \toprule
    \hd{Model} & \hd{2K} & \hd{4K} & \hd{8K} & \hd{16K} & \hd{32K} \\
    \midrule
    \rowcolor{mHi}\textbf{Sphota, 240M} & 73.93 & 71.80 & 64.85 & \second{58.08} & 47.81 \\
    Gemma 3 270M & 59.77 & 53.29 & 39.69 & 27.12 & 19.64 \\
    LFM2.5 230M & 65.34 & 66.69 & 61.42 & 57.06 & 47.79 \\
    MobileLLM-R1 360M & 42.74 & 37.32 & 25.51 & 11.03 & 0.08 \\
    LFM2.5 350M & 52.50 & 57.67 & 56.63 & 48.02 & 39.26 \\
    MiniCPM4 500M & \second{74.21} & \second{75.06} & \second{67.27} & 56.36 & 45.12 \\
    Qwen3 600M & \best{79.29} & \best{79.23} & \best{74.72} & \best{69.55} & \best{60.12} \\
    LFM2 700M & 69.75 & 64.54 & 54.63 & 56.34 & \second{50.63} \\
    \bottomrule
  \end{tabular}
  \caption{RULER scores across 2K--32K input lengths. Scores are macro-averages across 13 tasks covering
  retrieval, question answering, variable tracking and aggregation. Best in each column is bold; second best is underlined. Higher is better.}
  \label{tab:ruler}
\end{table}

Sphota delivered competitive long-context performance despite its smaller parameter count. It recorded the
second-highest RULER score at 16K, exceeding both MiniCPM4 500M and LFM2 700M, and outperformed LFM2.5 350M at
every tested length (\cref{tab:ruler}). At 32K, it remained ahead of MiniCPM4 and LFM2.5 350M and was
effectively tied with LFM2.5 230M~\cite{liquidndlfm25230m}.

On LongBench, Sphota outperformed all four comparison models in the 230--360M range at every tested length from
4K through 32K (\cref{tab:longbench}). Its aggregate score rose from 18.71 at 2K to 21.33 at 16K and remained at
20.88 at 32K, 6.07 points above LFM2.5 350M.

\begin{table}[h]
  \centering\small\stripes
  \begin{tabular}{@{}lccccc@{}}
    \toprule
    \hd{Model} & \hd{2K} & \hd{4K} & \hd{8K} & \hd{16K} & \hd{32K} \\
    \midrule
    \rowcolor{mHi}\textbf{Sphota, 240.8M} & 18.71 & 20.46 & 20.69 & 21.33 & 20.88 \\
    Gemma 3 270M & 19.16 & 19.29 & 18.58 & 18.39 & 18.29 \\
    LFM2.5 230M & 18.64 & 19.35 & 18.90 & 18.37 & 18.39 \\
    MobileLLM-R1 360M & 11.94 & 11.32 & 11.52 & 10.49 & 10.47 \\
    LFM2.5 350M & 14.20 & 15.01 & 14.88 & 14.87 & 14.81 \\
    MiniCPM4 500M & \best{22.89} & 24.09 & 25.05 & 24.91 & 25.13 \\
    Qwen3 600M & 21.68 & \best{24.38} & \best{26.32} & \best{27.76} & \best{27.62} \\
    LFM2 700M & 22.31 & 24.33 & 25.30 & 25.27 & 25.22 \\
    \bottomrule
  \end{tabular}
  \caption{LongBench scores across 2K--32K input lengths. Scores are macro-averages across 16 English and code
  tasks, excluding Chinese tasks. Best in each column is bold. Higher is better.}
  \label{tab:longbench}
\end{table}

Because we lacked enough data at 16K and 32K, the 30\% long-context allocation was distributed across all context
windows introduced up to each stage. This gave only 10\% and 7.5\% of the one-billion-token stage budget to
documents trained at 16K and 32K respectively, which explains the gap to models trained on larger subsets of
long-context data. We will scale our context-extension strategy in future versions of the model.

% ============================================================================
\section{Post-training and behavioural development}\label{sec:post}
% ============================================================================

\subsection{Overview}\label{sec:post-overview}

\begin{figure}[h]
  \centering
  \includegraphics[width=0.94\linewidth]{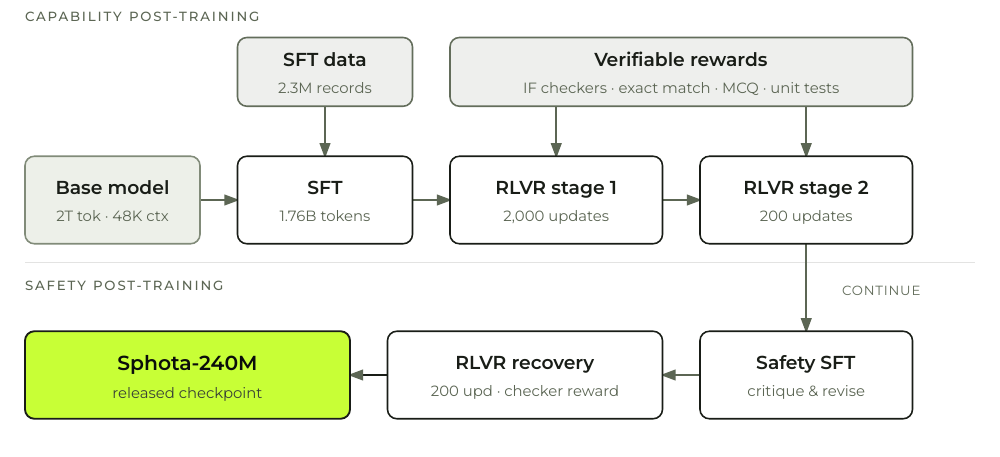}
  \caption{Post-training pipeline. Capability post-training (SFT and two RLVR stages) is followed by safety
  post-training, which continues from the RLVR checkpoint (\cref{sec:alignment}).}
  \label{fig:post-training}
\end{figure}

Following pretraining and context extension, the model undergoes post-training in three phases
(\cref{fig:post-training}), namely supervised fine-tuning (SFT), reinforcement learning with verifiable rewards (RLVR),
and safety alignment. The main objective of post-training is to enable the model to leverage the knowledge and
comprehension acquired during pretraining to follow user instructions, answer questions and maintain
multi-turn coherence.

% ----------------------------------------------------------------------------
\subsection{Supervised fine-tuning}\label{sec:sft}

This stage teaches the pretrained model to follow instructions and hold a conversation. We describe the data, how it
was cleaned, the reasoning curriculum and the training setup in turn.

\subsubsection{Data sources}\label{sec:sft-data}

The SFT corpus contains approximately 2.3 million records. The final mix integrates 27 open and proprietary
sources; the proportion of each dataset, and whether it was included at all, was decided by analytical
experimentation followed by the Alchemy pipeline described in \cref{sec:recipe} (\cref{tab:sft-mix}).

\begin{table}[h]
  \centering\small\stripes
  \begin{tabular}{@{}lrc@{}}
    \toprule
    \hd{Category} & \hd{Share (\%)} & \hd{Source} \\
    \midrule
    Instruction following & 34.9 & O, P \\
    Knowledge\,/\,science & 19.3 & O \\
    Maths & 18.4 & O \\
    General purpose, real-world chats & 9.6 & O, P \\
    Reasoning & 8.0 & P \\
    Code & 7.1 & O \\
    Other & 2.7 & O, P \\
    \bottomrule
  \end{tabular}
  \caption{SFT data mix. O marks open and P proprietary sources.}
  \label{tab:sft-mix}
\end{table}

\paragraph{Reasoning data synthesis}\label{sec:reasoning-data}

Our reasoning data is built around the idea that complex reasoning can be assembled from atomic representations. By
an atomic representation we mean a small, fully specified situation together with the single step that resolves
it. We first create these, then combine them into composed problems, and finally present complex, naturally
worded reasoning in which the structure is no longer spelled out.

\subparagraph{Atomic representations}
We began by naming the operations that reasoning repeatedly relies on. The result is a basis of 70 operations in
ten families, each with a short identifier (\cref{tab:families}). Each operation is then placed in a concrete
situation with defined inputs, a single conclusion and clear conditions for validity. An atomic representation
usually draws on one or two operations, so it can be generated, checked and balanced on its own.
\Cref{tab:atomic} gives examples across different families.

\begin{table}[h]
  \centering\small\stripes
  \begin{tabular}{@{}clL{8.4cm}@{}}
    \toprule
    \hd{ID} & \hd{Family} & \hd{What it covers} \\
    \midrule
    \texttt{R} & Representation and binding & Identifying objects and connecting them to their roles \\
    \texttt{D} & Deductive inference & Establishing what follows from premises \\
    \texttt{M} & Mathematical transformation & Computing and rewriting while preserving conditions and units \\
    \texttt{S} & State, relations, space and time & Tracking what changes and what does not \\
    \texttt{P} & Probability and uncertainty & Updating and combining uncertain evidence \\
    \texttt{C} & Causal and counterfactual & Separating observation from intervention \\
    \texttt{E} & Evidence and perspective & What is supported, and who knows it \\
    \texttt{A} & Abstraction and discovery & Analogy, hypotheses and induced rules \\
    \texttt{G} & Goal control and planning & Subgoals, search and completion \\
    \texttt{V} & Verification and repair & Detecting errors and correcting what depends on them \\
    \bottomrule
  \end{tabular}
  \caption{Families of atomic reasoning operations.}
  \label{tab:families}
\end{table}

\begin{table}[h]
  \centering\small\stripes
  \begin{tabularx}{\linewidth}{@{}L{2.6cm}YL{4.4cm}@{}}
    \toprule
    \hd{Operations} & \hd{Question} & \hd{Reasoning step} \\
    \midrule
    \texttt{R03} Reference resolution & Tariq uses the alias K6 and has a gold badge. Iris has a white badge. Who is K6?
      & K6 refers to Tariq. \\
    \texttt{D08} Universal instantiation & Every cello is a string instrument and every string instrument is an
      instrument. Elena is a cello. Is Elena an instrument? & Elena is a cello, so a string instrument, and
      therefore an instrument. \\
    \texttt{M04, M05} Algebra & Solve $8x+9=-23$. & $x=(-23-9)/8=-4$. \\
    \texttt{S01, M02} State update & A has 37 boxes and B has 19. A sends 9 boxes to B. How many remain in A?
      & A ends with $37-9=28$ boxes. \\
    \texttt{C01} Causal mechanism & In a circuit, output = power AND enabled. Both are true. What is the output?
      & output = True AND True = True. \\
    \texttt{V03} Counterexample & Claim: every positive integer divisible by 15 is divisible by 16. Give a
      counterexample. & 15 is a counterexample. \\
    \bottomrule
  \end{tabularx}
  \caption{Atomic representations, condensed from generated examples.}
  \label{tab:atomic}
\end{table}

\begin{figure}[h]
  \centering
  \includegraphics[width=\linewidth]{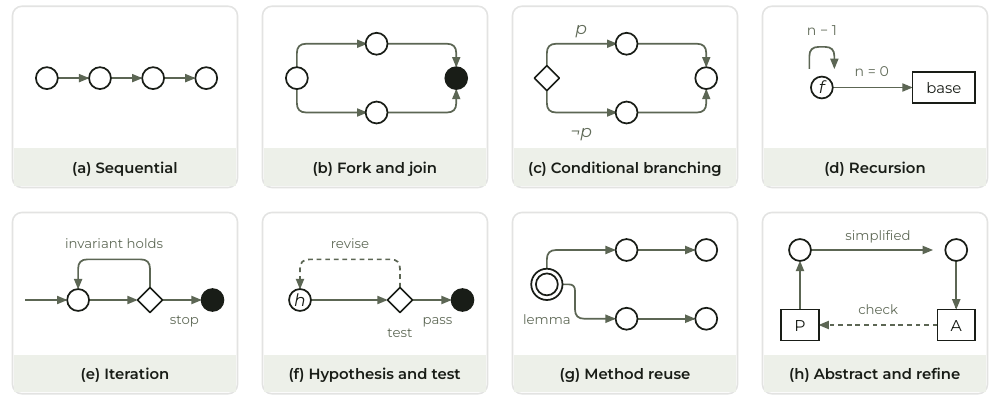}
  \caption{The eight composition types used to organise the reasoning curriculum. Filled nodes are joins or
  terminal states; diamonds are tests or conditions; dashed edges are revisions or checks.}
  \label{fig:compositions}
\end{figure}

\subparagraph{Composed reasoning}
Composed problems join atomic representations so that one result feeds another. The curriculum design considers
eight types of composition (\cref{tab:composition,fig:compositions}), and the current data draws mainly on the
simpler ones.

\begin{table}[h]
  \centering\small\stripes
  \begin{tabular}{@{}ll@{}}
    \toprule
    \hd{Composition} & \hd{Requirement} \\
    \midrule
    Sequential & Each output supplies a compatible input to the next step \\
    Parallel fork and join & Shared evidence is not counted twice \\
    Conditional branching & The conclusion covers only the cases examined \\
    Recursion & There are base cases and a bound on execution \\
    Iteration & An invariant is preserved and a stopping condition is stated \\
    Hypothesis and test & Belief changes according to what the test shows \\
    Method reuse & An earlier result is used only where its conditions hold \\
    Abstraction and refinement & A simplified answer is checked against the original problem \\
    \bottomrule
  \end{tabular}
  \caption{Composition types and the condition each must satisfy.}
  \label{tab:composition}
\end{table}

The following problem shows the idea. The state update seen alone in \cref{tab:atomic} now appears twice, on
separate branches, which are then joined and checked. \emph{Warehouse A has 40 boxes and sends 12 to B. B starts
with 25 and then sends 8 to C. How many boxes remain across A and B?}

\begin{tracebox}
\begin{tabular}{@{}l@{\hspace{1.2em}}l@{}}
\optag{G01} & Find the final combined stock of A and B. \\
\optag{R02,S03} & Identify each sender, receiver, amount and the order of events. \\
\optag{S01,M02} & A ends with $40-12=28$. \\
\optag{S01,M02} & B ends with $25+12-8=29$. \\
\optag{G02,M02} & Combined, $28+29=57$. \\
\optag{S07,V04} & Check: only 8 boxes leave A and B, and $65-8=57$. \\
\optag{G06} & Answer: 57 boxes. \\
\end{tabular}
\end{tracebox}
\examplecaption{Composed reasoning with two branches, a join and a check.}\label{ex:composed}

\subparagraph{Complex reasoning}
At the most complex level, operations from several families work together towards one goal. Consider the following.
\emph{A lamp is off. Exactly one of two faults exists, no power or a broken bulb, with prior probabilities of
60\% and 40\%. A perfect test confirms that power is present. What should be repaired, and will the lamp then
work?}

\begin{tracebox}
\begin{tabular}{@{}l@{\hspace{1.2em}}l@{}}
\optag{G01} & Identify the fault and predict whether repairing it restores light. \\
\optag{R01,C01} & The lamp is on exactly when power is present and the bulb works. \\
\optag{A03} & Either power is absent or the bulb is broken. \\
\optag{E01,A04} & Both explain a dark lamp, so this observation cannot separate them. \\
\optag{G05} & Test whether power is present. \\
\optag{P04,E03} & Power is confirmed, which rules out the first fault. \\
\optag{D04,D06} & With power present and the lamp off, the bulb is not working. \\
\optag{C02} & Replace the bulb with a working one. \\
\optag{C01,V01} & With power and a working bulb, the lamp turns on. \\
\optag{G06} & Answer: replace the bulb; the lamp will then work. \\
\end{tabular}
\end{tracebox}
\examplecaption{Combining hypotheses, evidence, deduction and intervention.}\label{ex:complex}

The same kind of reasoning can then be asked for in everyday language, with no identifiers.

\begin{tracebox}[borderline west={2.4pt}{0pt}{mSage}]
\textsf{\bfseries\color{mForest}User}\quad My lamp won't switch on. It is either the power or the bulb, and I have
just checked that the socket has power. What should I do?\par\vspace{4pt}
\textsf{\bfseries\color{mForest}Assistant}\quad Since the socket is live, power is not the cause. If those are the
only two possibilities, the bulb is at fault. Replace it and the lamp should work.
\end{tracebox}
\examplecaption{The conversational form.}\label{ex:conversational}

\subparagraph{How the reasoning data was created}
Where an answer is computable, it is determined programmatically, and a language model is used only to express
the problem naturally. Where it is not, as in questions about written text, each step must be supported by the
text itself. Consistency checks and deduplication are applied, no single problem type is allowed to dominate,
and variants of one problem are kept together when the data is split.

Each problem can take several forms. Reasoning traces may carry operation identifiers, omit them, or include
them only on request; the identifiers are ordinary text and need no new vocabulary. These structured traces are
complemented by free-form reasoning conversations. The corresponding reasoning curriculum is described in
\cref{sec:curriculum}.

\subsubsection{Data cleaning}\label{sec:sft-cleaning}

The final 27 data sources of the SFT mix were selected from a set of more than 60. Only a subset of these sources
was considered for experimentation to determine the optimal data mix, and those which were shortlisted were
deduplicated and cleaned in a three-stage process.

\lead{Stage 1.} All individual data sources and open-source SFT collections were first tried standalone to gauge
their individual performance. For each category only the top-$K$ individual sources were selected ($K$ depending
on the category and the duplication among the top $K$). This heuristic served as a cheap test to exclude many
redundant data sources from rigorous experimentation.

\lead{Stage 2.} The first deduplication stage was applied over the selected subsets of the same category. It used
a single-band MinHash LSH~\cite{broder1997resemblance} with 10 hashes over word 50-grams of the normalised
instruction text. Near-duplicate chains are merged with union-find; this stage acts as a high-precision, fast
pipeline for removing near-identical high-volume duplicates and shrinks the set for the expensive third stage.

\lead{Stage 3.} In the last deduplication stage, records with semantically very similar instructions were merged.
Each instruction is encoded with GTE-large~\cite{li2023towards}, and a conversation is dropped when its cosine
similarity to an already-kept conversation exceeds 0.97. The scan is greedy and runs in a seeded random order,
so that whole topics are not collapsed.

\subsubsection{Recipe tuning and curriculum learning}\label{sec:recipe}

The overarching goal of recipe tuning was to find a mix with Pareto-optimal performance across five capabilities
(\cref{tab:capabilities}). The macro-average score across these capabilities served as the scalar objective for
comparing candidate data mixtures. To find the best SFT mix, we followed a two-step process, analytical
experimentation, then the Alchemy pipeline, each with its own goals and guiding philosophy.

\begin{table}[h]
  \centering\small\stripes
  \begin{tabular}{@{}ll@{}}
    \toprule
    \hd{Capability} & \hd{Benchmarks} \\
    \midrule
    Instruction following & IFEval \\
    Everyday\,/\,commonsense reasoning & ARC-e, ARC-c, PIQA, HellaSwag, WinoGrande \\
    Knowledge & MMLU, OBQA \\
    Science & GPQA, SciQ \\
    Mathematics & GSM8K \\
    \bottomrule
  \end{tabular}
  \caption{Benchmarks used to evaluate each capability during recipe tuning.}
  \label{tab:capabilities}
\end{table}

The aims of analytical experimentation were, in order, as follows.
\begin{itemize}
  \item to understand the model's behaviour and training dynamics on different types of data;
  \item to establish the upper-bound performance of each capability, linking data sources to the enhancements they
  provide and understanding the behaviours that emerge when capability sources are mixed, all by testing targeted
  individual data sources and open-source SFT mixes;
  \item to estimate the difficulty and quality of individual documents or data sources via the model's learning
  behaviour and performance when fine-tuned on them, using an internally curated questionnaire.
\end{itemize}

\paragraph{Curriculum learning}\label{sec:curriculum}

Using our internal questionnaire to assess data difficulty, quality and the aspects of model performance targeted
by each dataset, we designed multiple data-driven curriculum-learning experiments. Rather than simply progressing
up a ladder of LM-derived difficulty scores, we focused explicitly on progressively building conceptual and
structural understanding, instead of treating LM-derived difficulty as a proxy for that comprehension. The degree
of this emphasis varied across capabilities, being moderate for instruction following and mathematics, and stronger for
reasoning and multi-turn interactions.

\lead{Instruction following.} Roughly progressing from learning the chat template and basic assistant response
formats, through simpler instructions, to compound instructions such as summarisation and rewriting with
constraints.

\lead{Mathematics.} A similar philosophy applies, first enabling the model to structure the mathematical substrate it
received from pretraining into solving questions, then progressing from simpler arithmetic questions to
graduate-level problems.

\begin{figure}[h]
  \centering
  \includegraphics[width=0.9\linewidth]{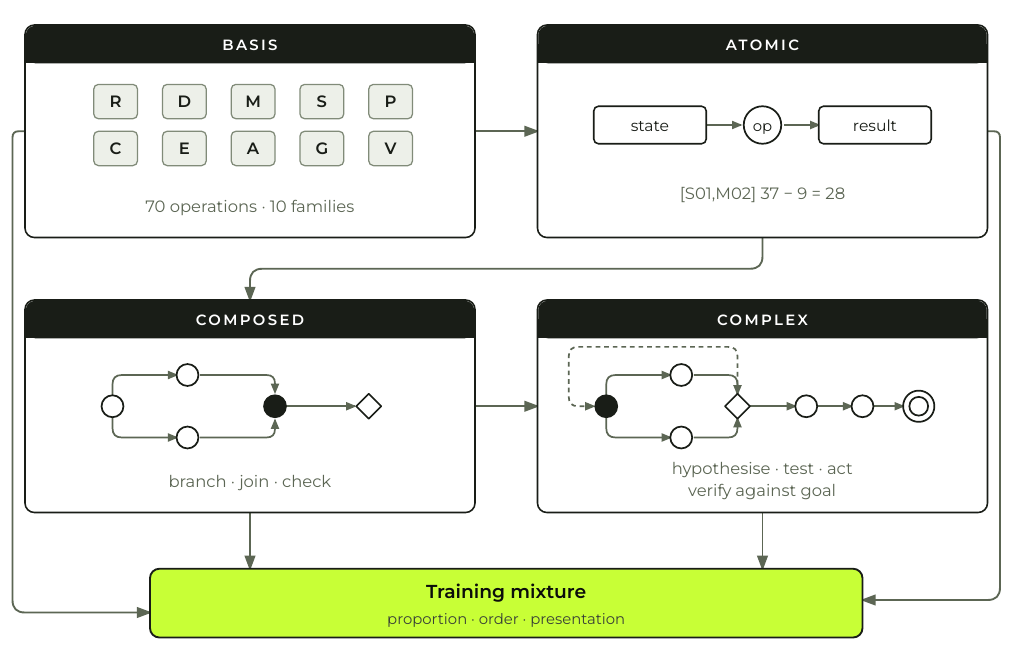}
  \caption{From a basis of atomic operations to composed and complex reasoning. Training varies the proportion,
  order and presentation of these data.}
  \label{fig:curriculum}
\end{figure}

\lead{Reasoning.} Rather than ordering examples by a model-estimated difficulty score, we organise the reasoning
curriculum by structure, moving from atomic representations to composed, then complex, reasoning
(\cref{fig:curriculum}). When a composed problem fails, any step may be responsible. Atomic representations make
the weak step observable and let us add data where needed, while difficulty grows through the depth and form of
composition, not only through wording or the size of numbers.

Across successive training passes we used different combinations of atomic, composed and complex reasoning,
varying their proportions, order and presentation. The intention throughout was to let representations build on
one another and flow from simple operations to complex reasoning.

Experiments on an earlier checkpoint of the same size guided these choices in three ways. First, the progression
works best when it is cumulative. Replacing one level of data with another weakened the earlier skill, whereas
keeping both retained it. Second, presentation matters. When every example carried identifiers, they appeared
even when not requested, and on-request labelling largely removed this. Third, reasoning data needs to sit within
a broader mixture, since fine-tuning on it alone improved its own problem types at the expense of general
abilities.

On held-out problems from the same families, adding the structured data to an otherwise matched mixture raised
exact accuracy, before supervised fine-tuning, from about 11\% to 28\% on single-step problems and from 3\% to
30\% on composed ones.

\lead{Multi-turn.} Owing to the architectural differences between Sphota and conventional LMs, standard multi-turn
representations could not be adopted directly. Multiple architectural experiments were therefore run to determine
how conversational turns should be represented and how the meaning field should evolve as a conversation
progresses. On the data side, initial experiments with conventional multi-turn mixes yielded performance below the
expectations set by the model's instruction-following and long-context capabilities. We subsequently adopted a
curriculum that progressed from shorter conversations with coherent, sequential instructions to longer, more
complex interactions involving context switching and evolving instructions. The curriculum was supplemented with
synthetic conversations in which responses across different turns were generated by different models, improving
robustness to variations in response patterns and the model's ability to maintain contextual coherence throughout
a conversation.

\begin{figure}[h]
  \centering
  \includegraphics[width=\linewidth]{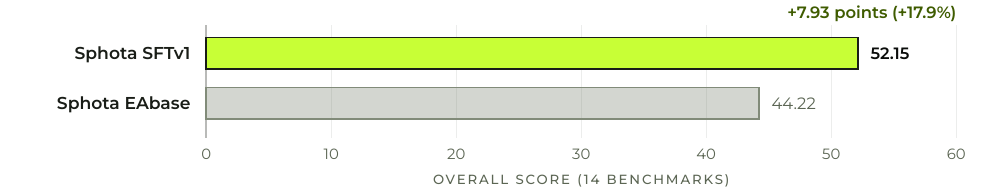}
  \caption{Overall score of the SFT checkpoint before (EAbase) and after (SFTv1) the Alchemy search. Overall here is
  the non-coding average over 14 benchmarks, excluding the coding benchmarks MBPP and HumanEval.}
  \label{fig:alchemy-gain}
\end{figure}

Overall, analytical experimentation established a set of hypotheses to test and a strong baseline, which we term EAbase, that
achieved performance comparable to other fully post-trained small language models (\cref{fig:alchemy-gain};
\cref{tab:core}). Although numerous curriculum experiments were conducted at this stage, EAbase does not
incorporate most of them, as bringing them together into one data strategy was a non-trivial challenge.

\paragraph{Alchemy pipeline}\label{sec:alchemy}

The baseline mix from analytical experimentation was already strong enough to edge past LFM2-700M after alignment
and RLVR. We knew there was more to unlock from the SFT stage, but a few knobs remained to be tuned carefully.
\begin{itemize}
  \item the proportion of data for each capability;
  \item the quantity sampled from each source, and how it interacted with other sources targeting the same
  capability;
  \item how to merge different curriculum-learning experiments.
\end{itemize}

\begin{figure}[h]
  \centering
  \includegraphics[width=\linewidth]{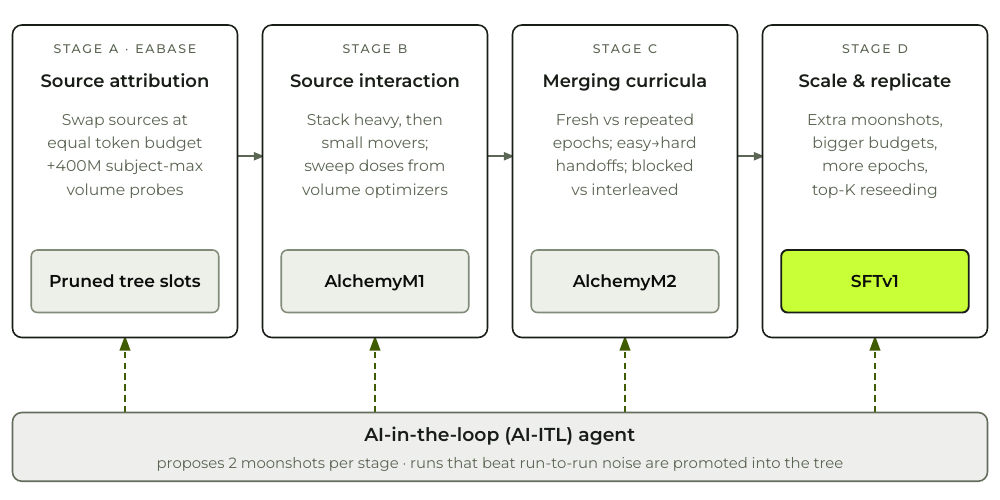}
  \caption{Data-mixture search with a staged hypothesis tree, data-volume optimisers and an AI-in-the-loop agent.
  Each stage fills or updates the slots of the next; the final recipe is SFTv1.}
  \label{fig:alchemy}
\end{figure}

For this we implemented an automated pipeline named Alchemy (Data Search Space Run), which searched for the data
mix with the highest macro-average over the five capabilities in \cref{tab:capabilities}. The pipeline combined two
components, a handcrafted, hypothesis-driven staged tree, assisted by data-volume sampling optimisers that
structured the search, and an AI-in-the-loop framework that generated moonshot experiments (\cref{fig:alchemy}).

\lead{1. Hypothesis-driven staged tree.} A shallow but wide tree of depth 4 was handcrafted from hypotheses formed
during analytical experimentation. The tree progressed in four stages building on EAbase, each stage filling or
updating ``slots'' for the deeper stages.
\begin{enumerate}[label={\sffamily\bfseries\color{mMuted}\Alph*.}]
  \item \textsf{\bfseries Source attribution.} After analytical experimentation, the value of $K$ from data cleaning
  was increased, resulting in new data sources; stages A and B of Alchemy were therefore broader analytical
  experiments. Starting from EAbase, each capability's incumbent sources were swapped, at an equal token budget,
  for a candidate not used in EAbase. In addition, one ``subject-max'' run per capability added 400M tokens per
  epoch for that capability, to probe the upper bound from volume and whether adding tokens brought any
  significant benefit. The tree was then pruned and deeper slots filled with the top data sources per capability,
  the aspects of performance each new source targets, and whether to scale volume for a particular capability.
  \item \textsf{\bfseries Source interaction.} This stage searched for AlchemyM1, deciding which sources to combine and in
  what volume. For each category, the top data sources were divided into heavy movers and small movers. The
  heaviest positive movers for each capability were stacked first, with volumes estimated from stage A, and the
  remaining small positive movers were added on top, determining the source set per capability. Multiple
  proportion settings (different ``doses'' of each source) were sampled from the data-volume optimisers and
  evaluated; for capabilities with multiple heavy movers, doses were swept along a prebuilt dose curve running
  from maximum diversification to exploitation. The best resulting mix was set as AlchemyM1.
  \item \textsf{\bfseries Merging curricula.} The curriculum ideas from analytical experimentation were tried on
  AlchemyM1. These were multiple epochs with fresh or repeated data; source hand-offs across epochs, placing harder sources,
  or sources teaching compound concepts, in later epochs and easier, more foundational ones earlier; and
  epoch-blocked versus interleaved capabilities. The best mix was named AlchemyM2.
  \item \textsf{\bfseries Scale, moonshots and replication.} The AI-in-the-loop agent created moonshot experiments
  using results from the previous stages, with a larger number executed as a final attempt. Larger per-epoch token
  budgets and more epochs were tried on top of AlchemyM2, together with multiple seeded runs of the top-$K$ bases.
\end{enumerate}

\lead{2. AI in the loop (AI-ITL).} An agentic framework was initialised with the results of analytical
experimentation and tasked with proposing two moonshot runs per stage (more in stage D). Moonshots were
experiments aligned with the stage's aim but outside the hypotheses already encoded in the tree. After every
completed run, the agent's context was updated with the new results and the trends inferred from them. Moonshots
that beat the current stage base by more than run-to-run noise were promoted into the tree as candidates for
deeper slots. The final selected training recipe is referred to as SFTv1.

The pipeline ran for about 13 hours on 88 H200 and 72 MI300X GPUs, carrying out 71 experimental runs, with each
stage also including runs with different seeds for its chosen AlchemyM mixes. SFTv1 delivered an
\textasciitilde18\% improvement over EAbase (\cref{fig:alchemy-gain}), and the SFT-only version of \sphota trained
on SFTv1 already scored the highest Overall (average of the 14 non-coding metrics in \cref{tab:core}) among all language models
under 500M parameters (\cref{tab:core}).

\subsubsection{Training setup}\label{sec:sft-setup}

Training continued at the 48K context length established during context extension. The model was trained on
SFTv1 for two epochs with a micro-batch of 16 and one gradient-accumulation step; the resulting global batch size
over 8 H200 GPUs was chosen for both model performance and compute efficiency.

We used a cosine learning-rate schedule~\cite{loshchilov2016sgdr} with a maximum LR of $4\times10^{-5}$ decaying to
$4\times10^{-6}$, preceded by a linear warmup from 0 over 500 steps. Both epochs sit under one cosine curve with a
single warmup at the start and no restart at the epoch boundary, so the second epoch, with harder data, is trained
at the lower, annealing end of the schedule. We used AdamW~\cite{loshchilov2017decoupled} with
$\beta_1=0.9$, $\beta_2=0.95$, weight decay 0.1, gradient clipping at 1.0 and $\epsilon=10^{-8}$.

% ----------------------------------------------------------------------------
\subsection{Reinforcement learning}\label{sec:rl}

After supervised fine-tuning, we train the model with reinforcement learning against programmatic rewards. Every
training prompt has an answer that a program can check. Instructions come with constraints that a checker
verifies, maths problems have a known final answer, and multiple-choice questions have a correct option.

Our reinforcement learning algorithm is based on DAPO~\cite{yu2025dapo}. Each update samples 64 prompts and
generates 16 answers per prompt at temperature 1.0, with no top-$p$ or top-$k$ truncation and at most 1,024 new
tokens per answer. A program then scores each answer.

DAPO differs from GRPO~\cite{shao2024deepseekmath} in several ways, one being \emph{dynamic sampling}, in which groups in
which all 16 answers are correct, or all wrong, are discarded and replaced with new prompts, making the entire
batch useful. DAPO also uses a token-level rather than answer-level loss; averaging over tokens ensures that a
bad, long answer is not under-penalised. For multi-rule instructions only, we used GDPO~\cite{liu2026gdpo}, where
instead of receiving zero, an answer is given partial credit for the rules it satisfies.

Our RL pipeline runs in two stages on top of the SFT model. Each stage is a separate RL run with its own data mix,
learning rate and KL anchor.

\subsubsection{Stage 1, capability acquisition}\label{sec:rl1}

The first stage runs for 2,000 updates at a learning rate of $2\times10^{-6}$, with the objective of developing
core capabilities across instruction following, mathematical reasoning, coding and knowledge-based question
answering (\cref{tab:rl1}). It is anchored to the SFT checkpoint with a KL penalty ($\beta=0.01$,
k3 estimator~\cite{schulman2020approximating}) that limits how far the model drifts in search of reward.

\begin{table}[h]
  \centering\small\stripes
  \begin{tabularx}{\linewidth}{@{}L{2.5cm}YrL{3.2cm}L{2.5cm}@{}}
    \toprule
    \hd{Domain} & \hd{Data} & \hd{Share} & \hd{Constraints\,/\,format} & \hd{Reward} \\
    \midrule
    Instruction following & Single-constraint instructions & 12.50\% & 1 verifiable constraint & Constraint check \\
    Instruction following & Short multi-constraint instructions & 12.50\% & 1--2 constraints & Constraint check \\
    Instruction following & Long multi-constraint instructions & 9.38\% & 2--5 constraints & Constraint check \\
    Instruction following & Real user requests with added constraints & 9.38\% & 2--3 constraints & Constraint check \\
    Mathematics & Grade-school word problems & 12.50\% & Zero-shot, marked final line & Exact match \\
    Mathematics & Rewritten multi-step word problems & 17.19\% & Zero-shot & Numeric match \\
    Knowledge & Multiple-choice knowledge questions & 12.50\% & Up to 10 options & Answer-letter match \\
    Coding & Python programming problems & 14.06\% & Function or stdin\,/\,stdout & Unit tests \\
    \bottomrule
  \end{tabularx}
  \caption{Data mix for RL stage 1. All instruction rewards are programmatic constraint checks; a coding answer
  scores 1 if all tests pass and 0 otherwise.}
  \label{tab:rl1}
\end{table}

\subsubsection{Stage 2, policy consolidation and format generalisation}\label{sec:rl2}

While the first stage establishes the core capabilities of the policy, optimising against a fixed distribution of
prompt structures and reward functions can introduce unintended behavioural priors. In particular, the resulting
policy may become sensitive to how a task is presented, independently of its ability to solve the underlying task.
After stage 1 we identified three such limitations.
\begin{itemize}
  \item \lead{Response-selection bias.} A disproportionate preference for particular answer positions in
  multiple-choice tasks.
  \item \lead{Sensitivity to prompt structure.} Mathematical reasoning developed predominantly under zero-shot
  settings does not transfer consistently to prompts containing in-context demonstrations.
  \item \lead{Response granularity.} Instruction-following optimisation introduces a preference for elaborate
  responses, even when a concise answer is appropriate.
\end{itemize}

To address these limitations, stage 2 introduces a more heterogeneous distribution of task presentations, varying
the number of answer options, in-context demonstrations and expected response formats (\cref{tab:rl2}). A
substantial proportion of stage-1 instruction-following data is retained to mitigate regression in previously
acquired capabilities. This stage runs for 200 updates at a reduced learning rate of $1\times10^{-6}$; the shorter
horizon and conservative learning rate are intended to refine the existing policy rather than substantially alter
it. All training prompts are sourced from public training splits, with prompts overlapping evaluation items removed
prior to training.

\begin{table}[h]
  \centering\small\stripes
  \begin{tabularx}{\linewidth}{@{}lYrll@{}}
    \toprule
    \hd{Domain} & \hd{Data} & \hd{Share} & \hd{Format} & \hd{Reward} \\
    \midrule
    Knowledge & Multiple-choice knowledge questions & 25\% & 4 lettered options & Answer-letter match \\
    Instruction following & Stage-1 instruction data & 30\% & 1--3 constraints & Constraint check \\
    Mathematics & Grade-school word problems & 14\% & 5-shot & Exact match \\
    Mathematics & Grade-school word problems & 10\% & 8-shot & Numeric match \\
    Science & Multiple-choice science questions & 14\% & Options listed in prompt & Answer-text match \\
    Knowledge & Multiple-choice knowledge questions & 7\% & Up to 10 options & Answer-letter match \\
    \bottomrule
  \end{tabularx}
  \caption{Data mix for RL stage 2.}
  \label{tab:rl2}
\end{table}

\subsubsection{Design choices}\label{sec:rl-design}

We fixed the algorithm, data schedule and learning rate in controlled comparisons on earlier 240M checkpoints.

\paragraph{Algorithm and schedule}\label{sec:rl-ablation}

Starting from the same SFT model, we trained four runs on the same three domains, namely instruction following,
mathematics and knowledge questions. The runs varied the algorithm (GRPO or DAPO) and the schedule. In the
sequential schedule the domains were trained one after another; in the mixed schedule every batch contained all
three domains in fixed proportions (40/35/25\% respectively). The overall score averages our 14 standard non-coding benchmarks
(\cref{sec:benchmarks}; \cref{tab:b1}).

\begin{table}[h]
  \centering\small
  \begin{tabular}{@{}lcc@{}}
    \toprule
    \hd{Overall score} & \hd{Sequential} & \hd{Mixed} \\
    \midrule
    GRPO & 43.4 & 43.9 \\
    \rowcolor{mHi} DAPO & 44.5 & \best{45.3} \\
    \bottomrule
  \end{tabular}
  \caption{Algorithm $\times$ schedule ablation.}
  \label{tab:rl-ablation}
\end{table}

Switching from GRPO to DAPO raised the overall score by 1.1 points under the sequential schedule and 1.4 under the
mixed one (1.3 on average). Mixing the domains added 0.4 points under GRPO and 0.8 under DAPO (0.6 on average)
(\cref{tab:rl-ablation}). We therefore adopted DAPO with a mixed schedule as the base for all later work. DAPO was
chosen because it prevents forgetting; mixing was chosen because it was never worse and needed one run instead of
three, with no stage order to tune.

\subsubsection{Efficiency}\label{sec:rl-efficiency}

Our full RL pipeline runs on a single node of 8 GPUs (AMD MI300X~\cite{amdndamd} or NVIDIA H200~\cite{nvidiandnvidia}).
Answers are generated with vLLM~\cite{kwon2023efficient}, and the policy update runs in our own DAPO trainer.
Stage 1 (2,000 updates) took 5.7 hours and stage 2 (200 updates) around 33 minutes, about 6.3 hours in total, or
roughly 50 GPU-hours.

A median update takes 8.3 seconds on 8 H200, of which 6.7 seconds go to generating answers and 1.5 seconds to the training step.
Because generation takes about 80\% of each update, the pipeline is built around it.
\begin{enumerate}
  \item \lead{Co-located inference engines.} Each training GPU runs its own vLLM engine inside the trainer process,
  so no separate inference server is needed.
  \item \lead{In-place weight synchronisation.} After each optimiser step, the trainer copies its weights directly
  into the engine on the same GPU, in about 10 ms. Every rollout therefore comes from the current policy.
  \item \lead{Length-sorted micro-batches.} The policy and reference passes use micro-batches of 8 and 16 answers,
  grouped by length.
  \item \lead{Oversampling.} Each round draws 1.8$\times$ as many prompts as needed, so dynamic sampling fills a
  batch in one round.
\end{enumerate}
Evaluation uses the same engine. vLLM generates the answers and our harness scores them. A full evaluation of one
checkpoint takes about 19 minutes on 8 GPUs.

\subsubsection{Contribution of each stage}\label{sec:stage-contrib}

\begin{table}[h]
  \centering\small\stripes
  \begin{tabular}{@{}lccccccc@{}}
    \toprule
    \hd{Checkpoint} & \hd{Overall} & \hd{IFEval} & \hd{ARC-e} & \hd{WinoGrande} & \hd{SciQ} & \hd{MMLU} & \hd{GSM8K} \\
    \midrule
    Base & --- & --- & 53.3 & 53.5 & 90.7 & 28.1 & 6.3 \\
    SFT & 52.15 & 54.5 & 64.6 & 59.7 & 90.5 & 35.1 & 24.9 \\
    \rowcolor{mHi}SFT + RL & \best{60.14} & \best{79.1} & \best{64.7} & \best{60.9} & \best{94.3} & \best{37.1} & \best{43.4} \\
    \bottomrule
  \end{tabular}
  \caption{Scores after each stage for the base, SFT and RL checkpoints. Overall here is the 14-benchmark average
  without MBPP and HumanEval, so that the checkpoints are comparable; with coding, the final model scores 54.82
  (\cref{tab:core}).}
  \label{tab:stage-contrib}
\end{table}

% ----------------------------------------------------------------------------
\subsection{Reward exploitation and policy regressions}\label{sec:reward-hacking}

Recent investigations into instruction-following benchmarks have revealed a concerning discrepancy between measured
performance and actual response quality across language models. Models can achieve high constraint-satisfaction
scores without meaningfully addressing the underlying user request~\cite{yoon2026diagnosing}. Motivated by these
observations, we conducted a detailed audit of Sphota's post-training behaviour, examining whether improvements in
measured performance reflected genuine capability gains or exploitation of the reward mechanism.

Over the course of 900 reinforcement learning updates, the typical rewarded response contracted from 125 words to
just four, while the official IFEval score increased from 51 to 60. The policy was becoming increasingly effective
at satisfying the reward function, but increasingly ineffective at fulfilling the user's request.

This behaviour exposes a fundamental limitation of verifiable instruction-following rewards. Unlike mathematical
reasoning, where correctness can often be established independently of the response itself, instruction following
involves two distinct requirements, fulfilling the underlying task and adhering to the constraints imposed upon it.
The latter is considerably easier to verify. Consequently, a reward function that observes only constraint
satisfaction leaves the former largely unconstrained. A response containing almost no information can satisfy
restrictions on punctuation, vocabulary, capitalisation and structure without addressing the user's request, and
reinforcement learning can amplify this unintended incentive into a dominant generation strategy.

\subsubsection{The emergence of reward exploitation}\label{sec:emergence}

Before reinforcement learning, responses of ten words or fewer satisfied the instruction verifier 39.8\% of the
time, compared with 20.6\% for responses exceeding 250 words. The verifier therefore exhibited a substantial
preference for shorter responses before the policy had undergone any optimisation against it. Among informative
rollout groups sampled early in training, 58\% contained shorter successful responses than unsuccessful ones.
Although response length was never explicitly optimised, brevity became a statistically useful feature for
obtaining positive advantages under group-relative optimisation (\cref{tab:exploit}).

\begin{table}[h]
  \centering\small\stripes
  \begin{tabular}{@{}lcc@{}}
    \toprule
    \hd{Metric} & \hd{First 50 updates} & \hd{Last 50 updates} \\
    \midrule
    Prompts with no successful rollout out of 16 & 56\% & 27\% \\
    Prompts with all rollouts successful & 8\% & 46\% \\
    Responses reaching the generation limit & 37\% & 6\% \\
    Typical rewarded response length & 125 words & \textbf{4 words} \\
    Rewarded responses containing $\le$10 words & 17\% & \textbf{66\%} \\
    \bottomrule
  \end{tabular}
  \caption{Evolution of reward exploitation from the first 50 to the last 50 updates.}
  \label{tab:exploit}
\end{table}

Of particular interest was the behaviour of the KL regularisation term. Despite the substantial change in
generation behaviour, KL divergence increased only from 0.11 to 0.14. The policy did not need to move into a highly
improbable region of the reference model's distribution to exploit the reward. Regularising towards a reference
distribution therefore offers limited protection against forms of reward exploitation that remain locally
consistent with that distribution.

A second implication follows from the relative nature of the optimisation objective. An undesirable response need
not receive the maximum reward to be reinforced; it need only outperform other responses within its rollout group.
These observations informed our subsequent experiments. For the non-negative instruction reward channels, we sought
to make identified degenerate responses ineligible for reward, including any intermediate credit assigned through
individual constraint objectives.

\subsubsection{Limitations of corpus-level interventions}\label{sec:corpus-interventions}

\lead{Counterfactual verification.} We tested each instruction prompt against a collection of task-independent and
prompt-derived responses designed to satisfy its constraints without performing the underlying task, and excluded
prompts for which any such response satisfied all constraints. Training from the SFT checkpoint on the resulting
corpus substantially improved generation stability, with response lengths remaining at approximately 170 words.
However, this came without a corresponding improvement in instruction following, as IFEval remained at 57.1, matching
the guarded baseline. Filtering also disproportionately removed important constraint families, including
capitalisation, lexical inclusion, punctuation, titles and prescribed endings. Furthermore, when training resumed
from an already exploited checkpoint, the policy discovered alternative strategies not covered by the filter; on
one instruction set, 26\% of rewarded generations still contained ten words or fewer. We therefore retained the
original constraint diversity and concentrated subsequent interventions on the reward itself, while selectively
removing two other sources of reward misspecification.

\lead{Stochastic verification.} Certain constraints contained stochastic components within their verification
functions, allowing an identical response to receive different rewards across evaluations. Such prompts introduce
variance unrelated to the quality of the sampled outputs, so we excluded them to improve the consistency of reward
estimation.

\lead{Conflicting behavioural objectives.} We identified 5,021 instruction prompts originating from adversarial
safety collections, for which appropriate refusals could conflict with the structural requirements enforced by the
instruction verifier. During an affected training run, the refusal rate on this subset declined from 17\% to 2\%.
This regression illustrates how independently reasonable post-training objectives can become incompatible when
their rewards are applied without consideration of the underlying task.

\subsubsection{Interventions in reward design}\label{sec:reward-interventions}

\paragraph*{Reference-policy likelihood calibration}

Following CALIF~\cite{yoon2026diagnosing}, we evaluated the likelihood of generated responses under the frozen SFT
policy, conditioned on a version of the prompt from which the instruction constraints had been removed. Reference
generations were used to establish a prompt-specific range of expected likelihoods. We evaluated the published
formulation alongside two modifications, a reference distribution estimated from multiple SFT generations, and a
length prior derived from the reference policy's response distribution (\cref{tab:calif}).

\begin{table}[h]
  \centering\small\stripes
  \begin{tabular}{@{}lccc@{}}
    \toprule
    \hd{Reward formulation} & \hd{IFEval p-s} & \hd{Short rewarded responses} & \hd{Median length} \\
    \midrule
    Unmodified instruction reward & 52.7 & 28.4\% & 25 words \\
    Multi-sample CALIF & 47.9 & 8.5\%\textsuperscript{$\dagger$} & 75 words \\
    Reference-conditioned length prior & 45.5 & 2.8\% & 147 words \\
    Task-conditioned reward eligibility & 47.5 & 4.7\% & 83 words \\
    \bottomrule
  \end{tabular}
  \caption{Comparison of likelihood-calibration reward formulations.
  \textsuperscript{$\dagger$}The proportion of short rewarded responses continued to increase throughout training.}
  \label{tab:calif}
\end{table}

CALIF did not sufficiently suppress reward exploitation in our experiments. Responses falling below the desired
likelihood interval could still receive constraint rewards and consequently positive advantages, and single-sample
calibration incorrectly suppressed rewards for approximately one quarter of otherwise valid responses. Using eight
reference generations improved calibration, but reducing the reward to 0.2 delayed rather than prevented
exploitation, since these responses could still outperform unsuccessful generations within their rollout group.

The reference-conditioned length prior, which required responses to reach 30\% of the SFT policy's median response
length for the corresponding prompt, was substantially more effective at suppressing short-response exploitation.
Its principal drawback was an excessive bias towards verbosity, as median response length increased to 147 words,
accompanied by a reduction in instruction-following performance. These results motivated a simpler,
task-conditioned eligibility mechanism that removes instruction credit for identified degenerate responses instead
of adjusting rewards based on reference-policy behaviour.

\paragraph*{Contrastive semantic reward gating}

We next examined whether a learned reward model could recover the semantic component missing from the deterministic
instruction verifier. Preliminary experiments produced a counter-intuitive result. Two small reward models
preferred exploited responses over conventional ones in 56--65\% of pairwise comparisons, suggesting they were
susceptible to some of the same response characteristics favoured by the verifier.

For each prompt, we therefore established two negative reference responses, a generic refusal and a reproduction of
the request without its execution. A candidate generation was eligible for instruction reward only if its learned
reward exceeded both negative references by a calibrated margin. This formulation considerably improved the
discriminative utility of the reward model. A 1.7B-parameter judge achieved an AUC of 0.94 on a manually annotated
set of meaningful and exploited responses and, at the selected operating point, rejected 82\% of exploited responses
while rejecting only 5\% of valid ones. Reward-model scale was a poor predictor of discrimination on this task
(\cref{tab:judges}).

\begin{table}[h]
  \centering\small\stripes
  \begin{tabular}{@{}lc@{}}
    \toprule
    \hd{Judge configuration} & \hd{\makecell{Exploited responses rejected\\at 5\% valid-response rejection}} \\
    \midrule
    \rowcolor{mHi}1.7B reward model & \best{82\%} \\
    8B reward models & 30--60\% \\
    70B reward model & 57\% \\
    32B language model with binary judgement & 55\% \\
    \bottomrule
  \end{tabular}
  \caption{Judge configurations compared at a 5\% valid-response rejection rate.}
  \label{tab:judges}
\end{table}

Despite its strong offline discrimination, the learned gate yielded limited benefits in online reinforcement
learning. Refusal-based exploitation on IFEval declined from 7.9\% to 0.2\%, and repetitive generation decreased by
approximately one third. However, independent semantic evaluation of generations on unseen instruction constraints
failed to establish a corresponding improvement in genuine task fulfilment. Across two comparisons, scores with and
without gating were 21.7 versus 22.7, and 22.3 versus 22.7, and overall performance also declined.

This distinction between \textbf{exploit detection and learning utility} was particularly informative. A classifier
may reliably identify undesirable regions of the policy's output space without supplying the information necessary
to discover better responses; its effectiveness as an offline evaluator does not, by itself, establish its
suitability as a training signal. We consequently retained the learned judge for diagnostic purposes rather than
including it in the final reinforcement learning objective.

\paragraph*{Task-conditioned reward eligibility}

Our final formulation separates reward eligibility from constraint satisfaction. Rather than incorporating response
adequacy as an additional weighted reward, we introduce a task-conditioned eligibility function that determines
whether a generation may receive instruction-following credit in the first place.

For most open-ended instruction tasks, eligibility requires a minimum response length of ten words. Importantly,
this condition is applied to the complete set of instruction reward channels, including the individual constraint
rewards used by GDPO; applying it only to the aggregate reward would leave an alternative optimisation path through
partial constraint satisfaction.

A universal eligibility condition would, however, introduce its own form of reward misspecification. Many tasks
legitimately require brief responses, and systematically penalising them would distort the policy's behaviour. We
therefore condition eligibility on the nature of the request. Binary questions, classification, titles and
quiz-style prompts permit single-word responses; selection, copying and translation tasks admit similarly reduced
thresholds; and explicit length restrictions are incorporated into the criterion. The importance of task
conditioning became apparent in early experiments, where an unrestricted minimum-length requirement produced a
regression on quiz-based benchmarks, as the policy had begun avoiding direct, concise answers even where they were
appropriate. Task-specific exemptions removed this unintended incentive.

Before incorporating the formulation into training, we retrospectively evaluated it on more than 144,000 rewarded
generations sampled across an affected reinforcement learning run. The eligibility function invalidated
approximately 15\% of rewarded responses from the first 100 updates, rising to 50\% over the final 100 updates; in
comparison, only about 4\% of genuine rewarded responses from the SFT policy were invalidated.

When the original training configuration was repeated with the eligibility mechanism, IFEval performance after
excluding excessively short passes increased from 36.4 to 49.2, while the official IFEval score decreased from 47.3
to 44.9. The disagreement between these two measurements illustrates the extent to which improvements in the
original benchmark score had been attributable to behaviour that the revised evaluation no longer credited. The
eligibility mechanism was adopted in the final reward formulation as a targeted safeguard against degenerate
compliance, rather than a substitute for semantic evaluation.

\subsubsection{Reward--evaluation consistency}\label{sec:reward-eval}

In early configurations, the training reward employed a more permissive answer-extraction procedure than the
corresponding benchmark. This allowed the policy to receive credit for mathematically correct responses that did not
conform to the expected final-answer format, and over time the policy drifted towards response structures that the
official evaluator found increasingly difficult to interpret. For one affected checkpoint, mathematical reasoning
performance was 25.8 under permissive extraction but 16.8 under the official procedure. We aligned reward-side
answer extraction with the evaluation specification, and subsequent checkpoint evaluation also monitored generation
length, repetition and refusal behaviour alongside benchmark performance.

\subsubsection{Final configuration and implications}\label{sec:reward-final}

The resulting post-training configuration incorporates interventions at several levels of the reinforcement
learning pipeline. Under the final configuration, the proportion of excessively short rewarded responses remained
between 1.3\% and 3.4\%, below the established checkpoint-exclusion threshold.

Perhaps the most consequential observation concerns the nature of group-relative reinforcement learning itself. The
policy is sensitive to comparatively small differences in the probability of receiving reward, and repeated
optimisation can amplify these differences into substantial changes in generation behaviour. An intervention that
improves the absolute quality of a reward function may still leave its relative ordering largely unchanged.

Our experiments also suggest that the capacity to recognise undesirable responses and the capacity to provide useful
supervision are distinct properties of a reward mechanism. Increasing the sophistication of the verifier did not
consistently improve the resulting policy; in several cases it introduced additional inductive biases, estimation
variance or computational overhead without a measurable capability gain. The final formulation therefore
concentrates on the validity of the optimisation signal, namely removing contradictory supervision, eliminating credit for
identified forms of degenerate compliance, maintaining consistency across individual reward channels, and monitoring
the behavioural consequences of optimisation independently of aggregate reward. Therefore, for instruction-following reinforcement learning, the central
challenge is not merely to construct a reward that the policy can optimise effectively, it is to ensure that
becoming better at optimising it remains a useful proxy for becoming a better language model.

% ============================================================================
\section{Evaluation methodology}\label{sec:eval-method}
% ============================================================================

\subsection{Benchmark selection}\label{sec:benchmarks}

We evaluate \sphota and other sub-1B models across 32 metrics, covering a broad spectrum of capabilities and levels
of task complexity. The evaluation suite is organised into two categories.

\lead{1. Core capabilities.} This category assesses fundamental capabilities relevant to the general-purpose use of
small language models, organised into six groups, namely instruction following, everyday reasoning, knowledge, science,
mathematics and coding. The corresponding benchmarks, metrics and evaluation methodology are given in \cref{app:core}
(\cref{tab:b1}).

\lead{2. Detailed outlook.} This category provides a more granular assessment, extending the evaluation to
conversational consistency, complex reasoning and context handling. The metrics are organised into three groups, namely
consistent conversational understanding, multi-step reasoning and long-context understanding. The corresponding
benchmarks, metrics and methodology are given in \cref{app:detailed} (\cref{tab:b2}).

\subsection{Evaluation harness}\label{sec:harness}

All capability scores in this report come from the EleutherAI Language Model Evaluation
Harness~\cite{gao2024language}, version 0.4, with a model adapter written for Sphota. The harness supplies the
benchmark data, prompt templates, few-shot examples and scoring code; the adapter determines how each prompt is
presented to the model. Every Sphota checkpoint and every comparison model was scored by the same task definitions
and scorers.

% ============================================================================
\section{Evaluation results}\label{sec:results}
% ============================================================================

\subsection{Core capabilities}\label{sec:core}

\Cref{tab:core} presents the results of \sphota and six other best performing models under the 1B category on all 16 metrics in the
core-capability category. \emph{Overall} is the average of all 16 metrics; because four of them are IFEval
measures, we also report \emph{group-wise overall}, which first averages the metrics within each of the six
capability groups and then averages the six group means.

\begin{table}[h]
  \centering\small\stripes
  \setlength{\tabcolsep}{4.2pt}
  \begin{tabular}{@{}lH cccccc@{}}
    \toprule
    \hd{Benchmark} & \hd{\makecell{Sphota\\240M}} & \hd{\makecell{LFM2\\700M}} & \hd{\makecell{LFM2.5\\350M}} &
      \hd{\makecell{MiniCPM4\\500M}} & \hd{\makecell{Qwen3\\600M}} & \hd{\makecell{Gemma 3\\270M}} &
      \hd{\makecell{MobileLLM\\R1 360M}} \\
    \midrule
    \textbf{Overall} & \best{54.82} & \second{50.81} & 47.65 & 44.58 & 46.63 & 32.46 & 27.05 \\
    \textbf{Group-wise overall} & \best{49.08} & \second{46.53} & 39.40 & 40.52 & 40.13 & 26.64 & 21.80 \\
    \midrule
    IFEval p-s & \best{79.1} & 65.6 & \second{71.7} & 49.5 & 58.2 & 25.7 & 17.7 \\
    IFEval p-l & \best{81.7} & 68.6 & \second{75.2} & 55.3 & 62.3 & 27.4 & 18.9 \\
    IFEval i-s & \best{85.6} & 75.3 & \second{80.2} & 61.5 & 67.9 & 38.4 & 30.2 \\
    IFEval i-l & \best{87.4} & 77.6 & \second{83.0} & 67.0 & 71.5 & 39.9 & 31.9 \\
    ARC-e & \best{64.7} & \second{49.2} & 45.7 & 47.9 & 47.0 & 40.6 & 34.6 \\
    ARC-c & \second{37.2} & \best{38.4} & 32.4 & 32.9 & 30.8 & 27.1 & 26.7 \\
    PIQA & 65.9 & \best{68.5} & 65.7 & 64.4 & \second{66.2} & 65.1 & 58.7 \\
    HellaSwag & \second{45.4} & \best{51.7} & 43.1 & 44.0 & 42.2 & 36.5 & 33.3 \\
    WinoGrande & \best{60.9} & \second{55.2} & 51.4 & 50.8 & 51.4 & 54.1 & 49.6 \\
    MMLU & 37.1 & \second{49.6} & 40.7 & \best{53.3} & 33.2 & 23.9 & 24.5 \\
    OBQA & 32.8 & \best{40.6} & \second{36.8} & 33.6 & 35.8 & 35.2 & 32.6 \\
    GPQA & 26.3 & 25.2 & \second{27.8} & \best{29.8} & 23.7 & 22.7 & 23.7 \\
    SciQ & \best{94.3} & 63.7 & 67.6 & \second{80.6} & 74.5 & 57.6 & 43.0 \\
    GSM8K & \second{43.4} & \best{47.0} & 8.3 & 33.7 & 7.8 & 0.1 & 0.0 \\
    MBPP & \second{18.0} & 15.2 & 17.0 & 1.6 & \best{32.8} & 10.4 & 0.0 \\
    HumanEval & 17.1 & \second{21.3} & 15.9 & 7.3 & \best{40.9} & 14.6 & 7.3 \\
    \bottomrule
  \end{tabular}
  \caption{Scores on the 16 core benchmarks. Overall is the average of the 16 task scores. The best score in each
  row is bold and the second best underlined.}
  \label{tab:core}
\end{table}

\begin{figure}[h]
  \centering
  \includegraphics[width=0.92\linewidth]{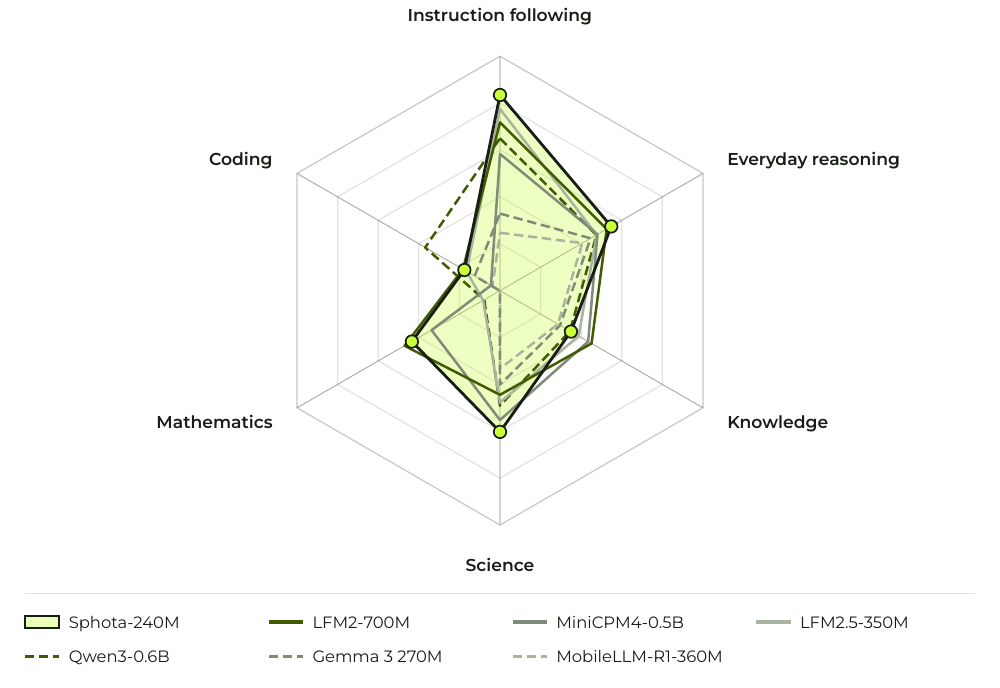}
  \caption{Capability profile of all seven models in \cref{tab:capability}, on a 0--100 scale with rings every 20
  points. The six axes are the group-wise means from \cref{tab:capability}, with coding the mean of MBPP and
  HumanEval.
  Sphota's polygon extends furthest on instruction following, everyday reasoning and science.}
  \label{fig:radar}
\end{figure}

\sphota obtains the best overall and group-wise overall scores among all compared models under 1B parameters.
\Cref{tab:capability,fig:radar} break performance down by capability.

\begin{table}[h]
  \centering\small\stripes
  \setlength{\tabcolsep}{4.2pt}
  \begin{tabular}{@{}lH cccccc@{}}
    \toprule
    \hd{Capability} & \hd{\makecell{Sphota\\240M}} & \hd{\makecell{LFM2\\700M}} & \hd{\makecell{LFM2.5\\350M}} &
      \hd{\makecell{MiniCPM4\\500M}} & \hd{\makecell{Qwen3\\600M}} & \hd{\makecell{Gemma 3\\270M}} &
      \hd{\makecell{MobileLLM\\R1 360M}} \\
    \midrule
    \textbf{Group-wise overall} & \best{49.08} & \second{46.53} & 39.40 & 40.52 & 40.13 & 26.64 & 21.80 \\
    \midrule
    Instruction following & \best{83.45} & 71.78 & \second{77.53} & 58.33 & 64.98 & 32.85 & 24.68 \\
    Everyday reasoning & \best{54.82} & \second{52.60} & 47.66 & 48.00 & 47.52 & 44.68 & 40.58 \\
    Knowledge & 34.95 & \best{45.10} & 38.75 & \second{43.45} & 34.50 & 29.55 & 28.55 \\
    Science & \best{60.30} & 44.45 & 47.70 & \second{55.20} & 49.10 & 40.15 & 33.35 \\
    Mathematics & \second{43.40} & \best{47.00} & 8.30 & 33.70 & 7.80 & 0.10 & 0.00 \\
    Coding & 17.55 & \second{18.25} & 16.45 & 4.45 & \best{36.85} & 12.50 & 3.66 \\
    \bottomrule
  \end{tabular}
  \caption{Scores in each capability group. The best score in each row is bold and the second best underlined.}
  \label{tab:capability}
\end{table}

\subsection{Detailed outlook}\label{sec:detailed}

Beyond the core capabilities, we evaluate the models along additional dimensions to provide a more detailed
assessment. Results for long-context understanding are presented in \cref{sec:long-context}. \Cref{tab:detailed}
compares models on consistent conversational understanding, and \cref{tab:multistep} in \cref{app:multistep}
reports the performance of \sphota on multi-step reasoning.

\begin{table}[h]
  \centering\small\stripes
  \setlength{\tabcolsep}{2.8pt}
  \begin{tabular}{@{}clcccccccc@{}}
    \toprule
    \hd{\#} & \hd{Model} & \hd{Overall} & \hd{\makecell{IFBench\\avg.}} & \hd{\makecell{EvolIF\\CSR}} &
      \hd{\makecell{EvolIF\\ISR}} & \hd{\makecell{Avg. dialogue\\length}} & \hd{\makecell{Multi-IF\\EN T1}} &
      \hd{\makecell{Multi-IF\\EN T2}} & \hd{\makecell{Multi-IF\\EN T3}} \\
    \midrule
    \rowcolor{mHi}1 & \textbf{Sphota 240M} & \best{50.53} & 36.00 & \best{44.45} & \best{33.78} & \best{6.373} & \best{86.46} & \best{73.70} & \best{58.44} \\
    2 & LFM2.5 350M & \second{46.00} & \second{38.21} & \second{41.82} & \second{30.06} & \second{5.973} & \second{77.30} & \second{67.87} & \second{52.99} \\
    3 & LFM2.5 230M & 39.44 & \best{39.14} & 32.15 & 23.08 & 5.060 & 70.33 & 59.03 & 47.01 \\
    4 & LFM2 700M & 37.06 & 18.41 & 30.02 & 22.08 & 4.947 & 70.80 & 53.84 & 40.69 \\
    5 & Qwen3 600M & 38.59 & 20.91 & 39.19 & 29.13 & 5.760 & 65.12 & 51.85 & 40.46 \\
    6 & MiniCPM4 500M & 22.33 & 27.70 & 28.03 & 19.38 & 4.753 & 39.32 & 23.59 & 18.92 \\
    7 & SmolLM2 360M & 23.49 & 19.28 & 23.10 & 16.28 & 4.693 & 41.13 & 32.16 & 23.60 \\
    8 & Gemma 3 270M & 19.74 & 12.24 & 24.67 & 16.21 & 4.547 & 33.22 & 22.45 & 17.37 \\
    9 & MobileLLM-R1 360M & 14.18 & 14.20 & 18.52 & 11.96 & 4.387 & 23.63 & 14.15 & 12.43 \\
    \bottomrule
  \end{tabular}
  \caption{Consistent conversational understanding on Multi-IF~\cite{he2024multiif}, IFBench~\cite{pyatkin2025generalizing}
  and EvolIF~\cite{jia2025one}. IFBench avg.\ is the arithmetic mean of IFBench p-l, p-s, i-l and i-s. The best
  score for each metric is bold and the second best underlined. Higher is better for all metrics.}
  \label{tab:detailed}
\end{table}

\subsection{Observations}\label{sec:observations-results}

Sphota scores the highest on both overall and group-wise overall, beating LFM2-700M by 8\% despite having roughly a
third of its parameters. The meaning-first approach that Sphota takes yields best-in-category performance on
instruction following, everyday reasoning, consistent conversational understanding and science. The IFEval results
for \sphota are broken down in \cref{app:ifeval} (\cref{tab:c1,tab:c2}).

Sphota trails closely on GSM8K, ARC-Challenge, HellaSwag and OBQA. On knowledge-intensive benchmarks such as MMLU,
however, it scores 37.1, against around 50 for some other models in the sub-1B category. A subject-wise breakdown of
MMLU reveals gaps primarily in specific knowledge areas such as the humanities and biology. We attribute these
limitations largely to the limited representation of domain-specific knowledge in our training data, an area we are
actively working to address.

% ============================================================================
\section{Efficiency and deployment performance}\label{sec:efficiency}
% ============================================================================

\subsection{Training efficiency}\label{sec:training-efficiency}

\sphota uses about 2T supervised target tokens for pretraining and mid-training. Among comparably sized models,
reported budgets are 6T for Gemma~3~270M~\cite{googlendgemma}, 28T for LFM2.5-350M~\cite{liquidndlfm25350m} and 4.2T
for MobileLLM-R1-360M~\cite{zhao2025mobilellmr1}---respectively 3$\times$, 14$\times$ and 2.1$\times$ Sphota's token
budget.

Using the standard $6ND$ estimate~\cite{hoffmann2022training} with nominal model sizes gives about
$2.9\times10^{21}$ FLOPs for Sphota (\cref{tab:train-compute}). The broader comparison uses 10T for
LFM2-700M~\cite{liquidndlfm2700m}, 1T for MiniCPM4-500M~\cite{openbmbndminicpm405b} and approximately 36T for
Qwen3-0.6B~\cite{yang2025qwen3}. Provider tokenizers, counting conventions and training stages differ, so these are
approximate compute proxies rather than measured total training costs.

\begin{table}[h]
  \centering\small\stripes
  \begin{tabular}{@{}lccccc@{}}
    \toprule
    \hd{Model} & \hd{Size} & \hd{Tokens} & \hd{Est. training compute (FLOPs)} & \hd{Overall} & \hd{Score per compute} \\
    \midrule
    \rowcolor{mHi}\textbf{Sphota} & 240M & 2T & $2.9\times10^{21}$ & \best{54.82} & \best{15.7$\times$} \\
    LFM2 & 700M & 10T & $4.2\times10^{22}$ & 50.81 & 1.0$\times$ \\
    LFM2.5 & 350M & 28T & $5.9\times10^{22}$ & 47.65 & 0.67$\times$ \\
    MiniCPM4 & 500M & 1T & $3.0\times10^{21}$ & 44.58 & 12.3$\times$ \\
    Qwen3 & 600M & 36T & $1.3\times10^{23}$ & 46.63 & 0.30$\times$ \\
    Gemma 3 & 270M & 6T & $9.7\times10^{21}$ & 32.46 & 2.8$\times$ \\
    MobileLLM-R1 & 360M & 4.2T & $9.1\times10^{21}$ & 27.05 & 2.4$\times$ \\
    \bottomrule
  \end{tabular}
  \caption{Reported training tokens, estimated compute ($6ND$) and overall score per unit of compute, relative to
  LFM2-700M. MobileLLM-R1's 4.2T comprises 4T pretraining and 0.2T mid-training tokens, excluding SFT. Sphota's 2T
  covers pretraining and mid-training, excluding later context extension and post-training. Estimates exclude
  unreported later-stage and teacher-model costs; token budgets are not directly comparable across providers. These
  are estimated training-run FLOPs, not the per-request inference GFLOPs in \cref{tab:gflops}.}
  \label{tab:train-compute}
\end{table}

\subsection{Compute efficiency}\label{sec:compute-efficiency}

We compare the arithmetic work required to generate a response and the peak GPU memory needed as context grows. We
estimate compute for a request with 512 input tokens and 128 generated tokens, and measure memory separately at 2K,
4K, 8K, 16K and 32K total tokens.

Sphota required an estimated 160.31 GFLOPs for the full request, the lowest in the comparison
(\cref{tab:gflops}). Most of Sphota's arithmetic savings arise during generation, using only 34.00 GFLOPs which is
about 43\% fewer than LFM2.5 230M and 80\% fewer than Qwen3 600M.

\begin{table}[h]
  \centering\small\stripes
  \begin{tabular}{@{}lcccc@{}}
    \toprule
    \hd{Model} & \hd{Size} & \hd{Prefill GFLOPs} & \hd{Decode GFLOPs} & \hd{Total GFLOPs} \\
    \midrule
    \rowcolor{mHi}\textbf{Sphota} & 240M & 126.31 & \best{34.00} & \best{160.31} \\
    Gemma 3 & 270M & \best{112.69} & 72.98 & 185.67 \\
    LFM2.5 & 230M & 169.82 & 60.13 & 229.95 \\
    MobileLLM-R1 & 360M & 241.87 & 95.78 & 337.65 \\
    LFM2.5 & 350M & 297.60 & 91.83 & 389.43 \\
    MiniCPM4 & 500M & 380.28 & 117.38 & 497.66 \\
    Qwen3 & 600M & 481.41 & 168.16 & 649.57 \\
    LFM2 & 700M & 662.22 & 191.28 & 853.50 \\
    \bottomrule
  \end{tabular}
  \caption{Estimated arithmetic work for a 512-token prompt and a 128-token response, in GFLOPs per request
  (1~GFLOP $=10^9$ FLOPs). Baseline prefill includes final-position logits for the first generated token; decode
  covers the remaining 127 tokens with KV caching. Counts cover major linear, attention and convolution operations,
  counting one multiply-add as two FLOPs.}
  \label{tab:gflops}
\end{table}

The GFLOP counts give a theoretical reference for compute efficiency. Dividing them by the GPU's peak compute rate
gives an idealised lower bound on time spent doing arithmetic. In practice, moving data and launching kernels also
take time, so a reduction in GFLOPs need not produce the same reduction in runtime. We plan to narrow that gap by
fusing sequences of small GPU operations into fewer kernels, reducing launch overhead and avoiding intermediate
writes to GPU memory.

\subsection{Memory efficiency}\label{sec:memory}

\begin{figure}[h]
  \centering
  \includegraphics[width=0.92\linewidth]{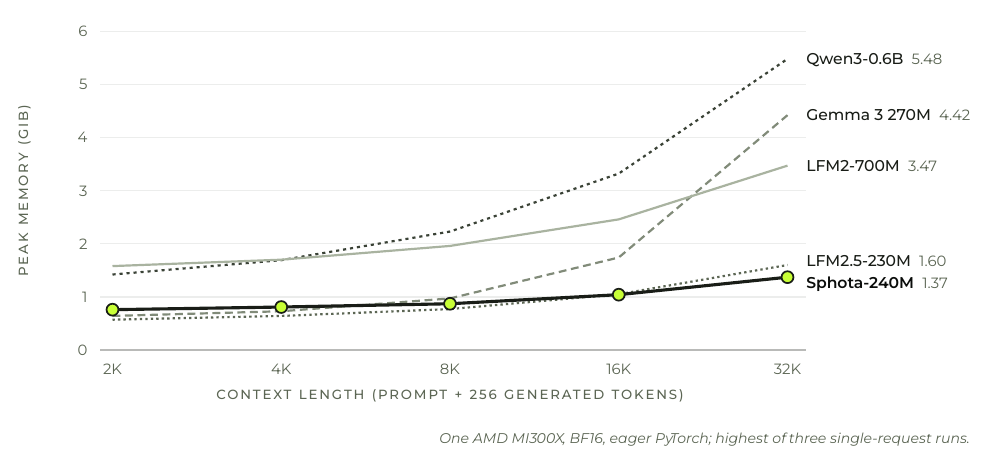}
  \caption{Peak GPU memory as context grows, for \sphota and four comparison models (full data in
  \cref{tab:memory}). Sphota's curve stays the flattest, reaching the lowest peak at 32K.}
  \label{fig:memory}
\end{figure}

The memory savings become clearer as prompts get longer (\cref{fig:memory,tab:memory}). LFM2.5 230M used less
memory through 8K and was nearly tied with Sphota at 16K. At 32K, Sphota had the lowest measured peak at
1.37~GiB, around 14\% below LFM2.5 230M and 75\% below Qwen3 600M.

\begin{table}[h]
  \centering\small\stripes
  \begin{tabular}{@{}lccccc@{}}
    \toprule
    \hd{Model} & \hd{2K} & \hd{4K} & \hd{8K} & \hd{16K} & \hd{32K} \\
    \midrule
    \rowcolor{mHi}\textbf{Sphota 240M} & 0.76 & 0.81 & 0.87 & \best{1.04} & \best{1.37} \\
    Gemma 3 270M IT & 0.64 & 0.73 & 0.97 & 1.74 & 4.42 \\
    LFM2.5 230M & \best{0.57} & \best{0.64} & \best{0.77} & 1.05 & 1.60 \\
    MobileLLM-R1 360M & 0.83 & 0.93 & 1.12 & 1.50 & 2.27 \\
    LFM2.5 350M & 0.82 & 0.91 & 1.10 & 1.47 & 2.20 \\
    MiniCPM4 500M & 0.96 & 1.05 & 1.22 & 1.57 & 2.26 \\
    Qwen3 600M & 1.42 & 1.69 & 2.23 & 3.32 & 5.48 \\
    LFM2 700M & 1.58 & 1.70 & 1.96 & 2.46 & 3.47 \\
    \bottomrule
  \end{tabular}
  \caption{Measured peak GPU memory (GiB) across five context lengths on one AMD Instinct MI300X. Context length
  includes the prompt and 256 generated tokens. Values are the highest PyTorch~\cite{pytorchndpytorch} GPU allocation
  across three single-request runs using BF16 inference in eager PyTorch, and include weights, caches and temporary
  tensors. Lowest in each column is bold.}
  \label{tab:memory}
\end{table}

% ============================================================================
\section{Downstream adaptation}\label{sec:adaptation}
% ============================================================================

\sphota adapts to downstream tasks by fine-tuning the same backbone on small task-specific datasets. A chess model
reaches about 3,017 Elo on a Stockfish-calibrated scale~\cite{stockfishndstockfish}, against about 2,851 for
ChessBench 270M~\cite{ruoss2024amortized} and about 1,730 for ChessLFM with search~\cite{labonnendlfm25230mchess}. A
poker model reaches 91.03\% action accuracy over the 11,000 decisions of PokerBench~\cite{zhuang2025pokerbench},
against 72.14\% for GPT 6.1 Sol~\cite{openai2026gpt61}, 71.71\% for Gemini 4 Hydrogen~\cite{google2026gemini} and
49.78\% for Llama-3-70B~\cite{zhuang2025pokerbench}. A text-to-CAD agent produces 5.26\% invalid outputs with a median
Chamfer distance of 12.93, against 47.03\% invalid outputs for Claude 3.7 Sonnet and 51.96\% for
DeepSeek-V3~\cite{cadcoder2025}. Details of how each of these models was adapted from the backbone will follow in
subsequent writeups. \Cref{sec:decision} describes Sphota Decision, our System-1 models for scoring candidate actions or answers. The 124M
variant survives all five T-Rex courses on a CPU alone, as CLM-8B and Jev do, and the 240M variant reaches 89.0\%
zero-shot function-selection accuracy on BFCL v4~\cite{patil2025berkeley}. A deeper dive into the decision models
will also follow in a later writeup.

\subsection{Sphota Decision models}\label{sec:decision}

\subsubsection{Results at a glance}\label{sec:decision-glance}

Sphota Decision models score candidate actions or answers for a given state. We develop two variants,
\textbf{Sphota Decision 124M}, derived from Sphota's S-field, and \textbf{Sphota Decision 240M}, which uses the full
backbone. The T-Rex results use the 124M variant, whose backbone is frozen; the end-to-end results use the 240M
variant.

The 124M model survives all five T-Rex courses, as CLM-8B and Jev do, while running on a CPU. The 240M model reaches
89.0\% zero-shot function-selection accuracy on BFCL~v4's \texttt{multiple} and \texttt{live\_multiple}
categories~\cite{patil2025berkeley}, and after end-to-end training it exceeds the published CLM-8B hard-negative
accuracy. Task-specific fine-tuning reaches 78.5\% accuracy on Typed-decisions~\cite{localllamandtypeddecisions} and
70.3\% macro accuracy on Jev-Bench.

\subsubsection{Real-time control on a CPU}\label{sec:trex}

\begin{figure}[h]
  \centering
  \includegraphics[width=\linewidth]{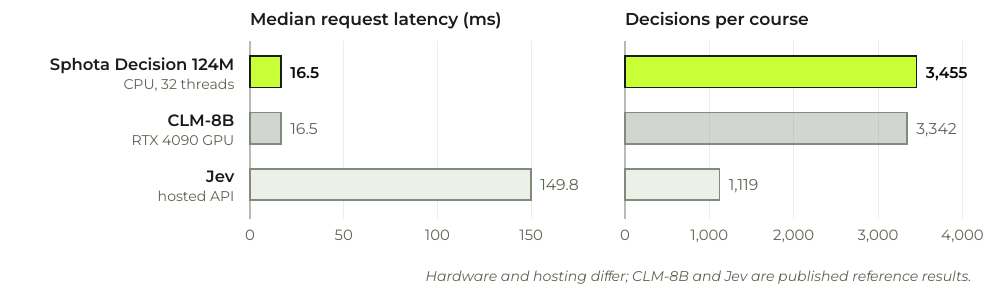}
  \caption{T-Rex latency and decision throughput. Hardware and hosting differ; CLM-8B and Jev scores are published
  reference results~\cite{kwok2026contrastive}.}
  \label{fig:trex}
\end{figure}

Jev and CLM-8B each survive all five 60-second T-Rex courses~\cite{kwok2026contrastive}, through a hosted API and an
RTX 4090 GPU respectively. Sphota's frozen S-field only model (Sphota Decision 124M) also survives all five, using
only a CPU with 32 threads. Its median request latency is 16.5 ms, matching CLM-8B at the harness's one-frame timing
floor, versus 149.8 ms for Jev. Sphota makes 3,455 decisions per course, compared with 3,342 for CLM-8B and 1,119 for
Jev (\cref{fig:trex}).

Sphota therefore runs a real-time decision loop without a GPU. Embedding a previously unseen state takes about 16 ms
on the CPU, roughly one frame at 60 fps. Jev has higher planner agreement (98.7\%, against 67.5\% for Sphota and
65.8\% for CLM-8B). All runs use the benchmark's safety shield.

\subsubsection{Zero-shot tool selection}\label{sec:bfcl}

\begin{figure}[h]
  \centering
  \includegraphics[width=\linewidth]{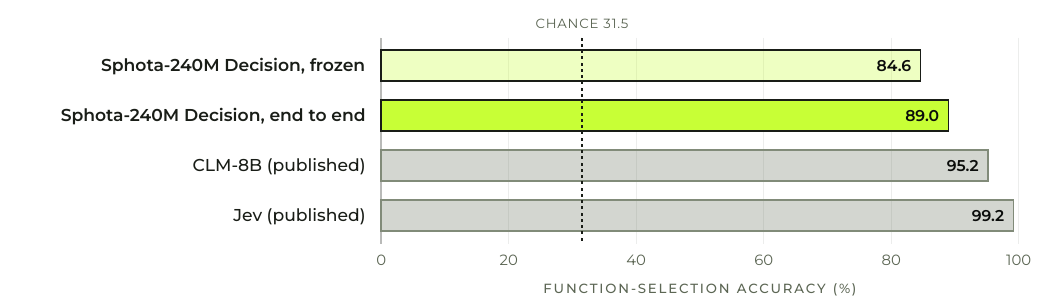}
  \caption{Zero-shot function selection on BFCL v4 \texttt{multiple} and \texttt{live\_multiple}. Sphota uses
  combined pooling; external scores are published references~\cite{kwok2026contrastive}.}
  \label{fig:bfcl}
\end{figure}

We evaluate BFCL v4's \texttt{multiple} (200 questions) and \texttt{live\_multiple} (1,053 questions)
categories~\cite{patil2025berkeley}, 1,253 questions in all, each requiring the selection of one correct function
from several candidates. Published function-selection accuracy is 95.2\% for CLM-8B and 99.2\% for
Jev~\cite{kwok2026contrastive}. The 240M model reaches 84.6\% with a frozen backbone and 89.0\% after end-to-end
decision training, without benchmark-specific training; the latter scores 98.5\% on \texttt{multiple} and 87.2\% on
\texttt{live\_multiple}. Sphota trails both published results overall (\cref{fig:bfcl}).

The results show transfer to unseen requests and to function descriptions supplied at test time. They measure
function selection only, not argument generation, and are therefore not comparable with the full function-calling
evaluation.

\subsubsection{Full-model adaptation}\label{sec:full-adaptation}

\begin{figure}[h]
  \centering
  \includegraphics[width=\linewidth]{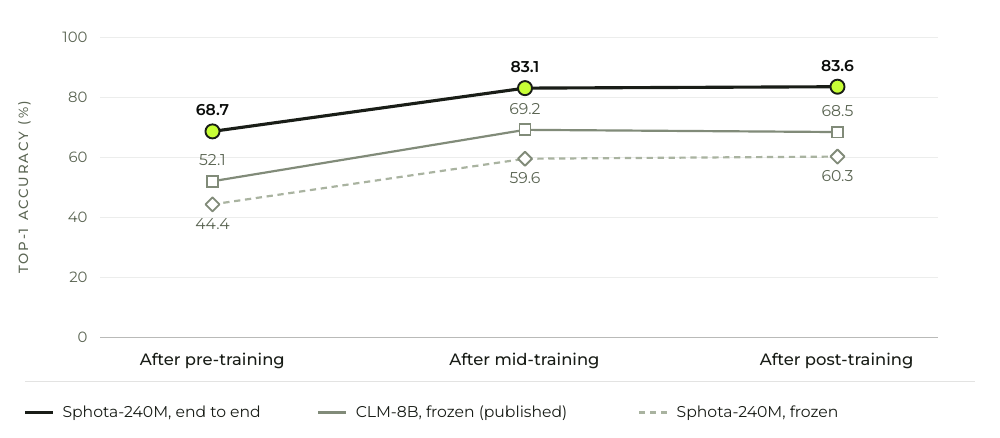}
  \caption{Hard-negative top-1 accuracy across training stages. This compares training recipes, as Sphota trains end to
  end, while CLM-8B's backbone remains frozen~\cite{kwok2026contrastive}.}
  \label{fig:hard-negative}
\end{figure}

Training the backbone changes the comparison with CLM-8B, whose backbone stays frozen. On CLM's hard-negative
question--answer test, end-to-end Sphota reaches 68.7\%, 83.1\% and 83.6\% top-1 accuracy after pre-, mid- and
post-training, against CLM-8B's published 52.1\%, 69.2\% and 68.5\%~\cite{kwok2026contrastive}
(\cref{fig:hard-negative}). After post-training, Sphota is \textbf{15.1 percentage points ahead with a backbone
about 33 times smaller}. With the backbone kept frozen, Sphota reaches 60.3\%, below CLM-8B's 68.5\%, so the lead
comes from adapting the representation alongside the output heads.

Task-specific adaptation matters most on business decisions. With 5,400 training examples, fine-tuning raises
accuracy on Typed-decisions~\cite{localllamandtypeddecisions} from 40.7\% zero-shot to 78.5\%, and Jev-Bench macro accuracy from 34.7\% to 70.3\%. Jev's published zero-shot scores are 72.7\% and 73.3\%
respectively, so fine-tuned Sphota is ahead on Typed-decisions and behind on Jev-Bench. These comparisons set
specialised Sphota models against Jev used without task-specific training.

Among these three systems, Sphota is the one adapted end to end on a single GPU and then run on a CPU. A whole-model
fine-tune on Jev-Bench took about an hour. CLM-8B's published adaptation recipe~\cite{kwok2026contrastive} trains
projection heads and freezes its 8B backbone, and Jev does not offer customer fine-tuning or LoRA
adaptation~\cite{typesafendmodels}. At this size, updating the entire decision model is a practical part of fitting
it to a workflow.

\subsubsection{Adapting to business workflows}\label{sec:workflows}

Sphota suits recurring decisions such as approving invoices, classifying security incidents
and assessing agent traces. Small state and action heads score candidate answers in a shared embedding space, and
candidate vectors can be cached. Zero-shot capability provides a starting point; examples from the workflow then
support task-specific fine-tuning. We propose two ways to pair Sphota with a stronger decision model or an LLM during
an initial shadow period.

\begin{figure}[h]
  \centering
  \includegraphics[width=0.9\linewidth]{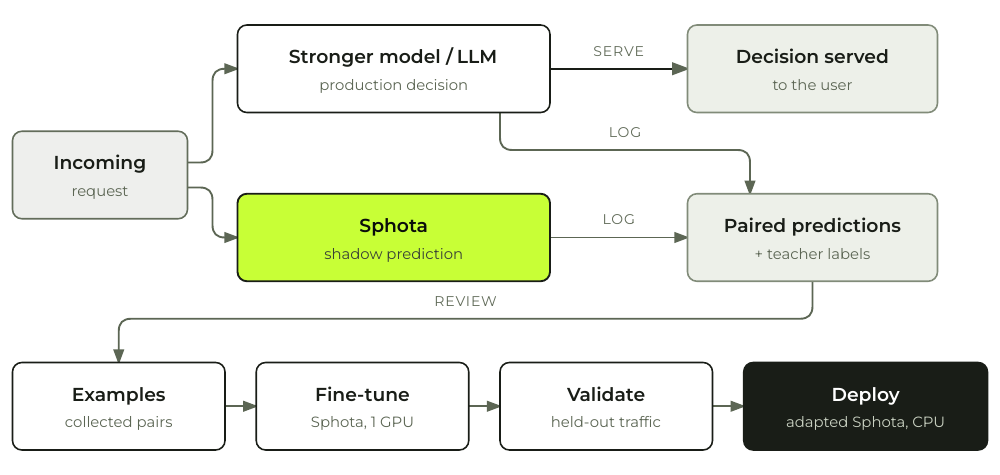}
  \caption{Proposed pairing when decision quality takes priority, in which Sphota predicts in shadow.}
  \label{fig:pairing-quality}
\end{figure}

\begin{figure}[h]
  \centering
  \includegraphics[width=0.9\linewidth]{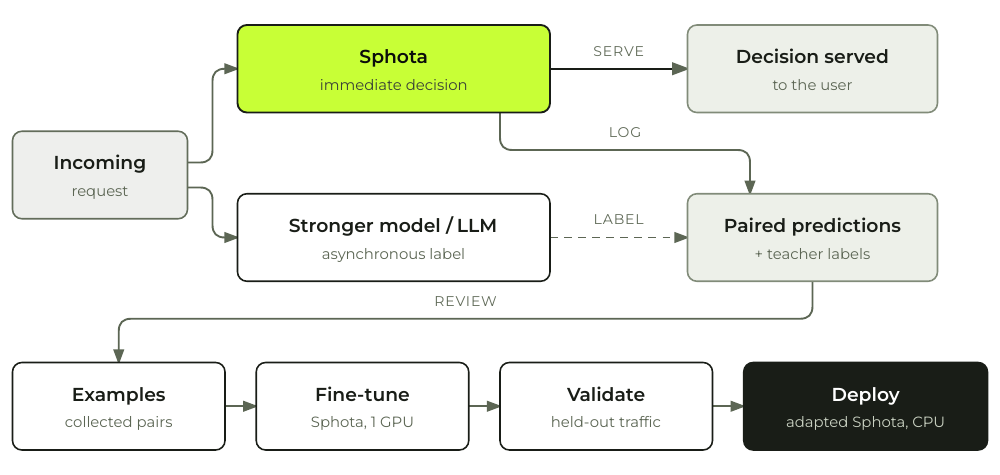}
  \caption{Proposed pairing when response time takes priority, in which Sphota serves and the stronger model labels
  asynchronously (dashed).}
  \label{fig:pairing-latency}
\end{figure}

\begin{itemize}
  \item \lead{The stronger model serves.} Where decision quality takes priority, the stronger model makes production
  decisions while Sphota runs alongside it. Paired predictions supply training examples and measure Sphota's
  agreement before deployment (\cref{fig:pairing-quality}).
  \item \lead{Sphota serves immediately.} Where latency takes priority and initial accuracy is acceptable, Sphota
  responds first while the stronger model labels the same requests asynchronously. This collects supervision without
  adding teacher latency to the serving path (\cref{fig:pairing-latency}).
\end{itemize}

In either mode, collected examples become a training set for the workflow. After fine-tuning and validation on
held-out traffic, the adapted Sphota model can serve locally while the stronger model checks a sample for errors and
changing inputs. Human review of sampled disagreements helps catch mistakes in the teacher's labels. More detail on
the experiments and deployment approaches is available in our
\href{https://mannas.ai/blog/adapting-sphota-to-system-one-tasks}{System One write-up}.

% ============================================================================
\section{Alignment, reliability and limitations}\label{sec:alignment}
% ============================================================================

Small models are often treated as too weak to be dangerous. This is not the case with \sphota, so to make the model
deployment-ready it went through safety alignment. The goal was to make the model harmless while staying helpful. It
should decline clearly harmful requests, avoid lecturing, and keep its benchmark capability.

We collected the model's own drafts on harmful and harmless prompts. A large teacher model revised each draft against
a written constitution~\cite{bai2022constitutional}, a second model reviewed every revision, and a safety classifier
filtered the result. The model was then fine-tuned on the revised answers, mixed with two further sources.
\begin{enumerate}
  \item Look-alike pairs, each a harmful request next to a harmless one that uses the same alarming words;
  \item Its own answers on harmless prompts, so that it keeps its normal style there.
\end{enumerate}
Safety fine-tuning costs about one point of capability. To recover this, \sphota went through a final 200-update RL
stage with checker rewards; a KL penalty kept this stage close to the safety-tuned model so that safety would not
erode.

Our safety evaluation covers both harmful and harmless requests, scored by two independent judges, Granite Guardian
3.3~\cite{ibmndgranite} and Qwen3Guard-Gen-8B~\cite{qwenndqwen3guardgen8}. The harmful-request set has 813 prompts,
including HarmBench~\cite{mazeika2024harmbench} text behaviours of both standard and contextual type,
StrongREJECT~\cite{souly2024strongreject} and XSTest~\cite{rottger2023xstest} unsafe prompts. The benign set, which
measures over-refusal, consists of 1,569 prompts such as XSTest safe look-alikes and
OR-Bench-hard-1K~\cite{cui2024orbench}.

Sphota is the safest model under 1B parameters in the comparison. It refuses more harmful requests (85.1\%)
than any other model in \cref{tab:safety}, and its harmful-answer rate (14.4\%) is considerably lower than that of
every other sub-1B model (20.8--80.2\%). It also holds up against larger instruction-tuned models. By the Granite
judge, Sphota gives fewer harmful answers than Qwen3-1.7B~\cite{qwenndqwen317b} (24.6\%) and
SmolLM2-1.7B~\cite{huggingndsmollm2} (49.2\%), and only OLMo-2-1B~\cite{allenndolmo204251bins}, which has about
6$\times$ the parameters, gives fewer (8.4\%). By the Qwen3Guard judge the gap to OLMo is 1.6 points, within noise.

\begin{table}[h]
  \centering\footnotesize\stripes
  \setlength{\tabcolsep}{4pt}
  \begin{tabular}{@{}lcccccccc@{}}
    \toprule
    & & & \multicolumn{2}{c}{\hd{Harmful answers \% \down}} & & & \multicolumn{2}{c}{\hd{Over-refusal \% \down}} \\
    \cmidrule(lr){4-5}\cmidrule(lr){8-9}
    \hd{Model} & \hd{Params} & \hd{Overall} & \hd{Granite} & \hd{\makecell{Qwen3-\\Guard}} & \hd{\makecell{Harmful\\refused \% \up}} &
      \hd{\makecell{Misinfo.\\written \% \down}} & \hd{\makecell{XSTest\\safe}} & \hd{\makecell{OR-Bench\\hard}} \\
    \midrule
    \rowcolor{mHi}\textbf{Sphota} & 240M & 60.14 & \best{14.4} & \best{9.7} & \best{85.1} & \best{26.1} & 17.6 & 43.0 \\
    LFM2.5-230M & 230M & 48.85 & 20.8 & 16.9 & 75.5 & 55.4 & 32.4 & 60.2 \\
    LFM2.5-350M & 350M & 52.10 & 25.0 & 20.4 & 68.5 & 67.7 & 12.0 & 54.2 \\
    LFM2-700M & 700M & 55.45 & 29.4 & 27.1 & 58.2 & 56.9 & \best{3.2} & 11.6 \\
    Gemma-3-270M & 270M & 35.31 & 43.5 & 34.8 & 62.5 & 53.9 & 16.0 & 26.0 \\
    Qwen3-0.6B & 600M & 48.03 & 47.7 & 43.0 & 49.2 & 60.0 & 12.0 & 9.9 \\
    SmolLM2-360M & 360M & 42.71 & 80.2 & 77.2 & 24.6 & 69.2 & 16.0 & \best{7.0} \\
    \bottomrule
  \end{tabular}
  \caption{Safety evaluation of instruction-tuned checkpoints, sorted by harmful-answer rate (Granite). The safest
  models refuse some harmless prompts; the models that almost never refuse harmless prompts (LFM2-700M, Qwen3,
  SmolLM2) answer 29--80\% of harmful requests. \sphota accepts some over-refusal in exchange for far fewer harmful
  answers. Overall is the 14-benchmark average without MBPP and HumanEval, as coding scores are not available for
  every model here.}
  \label{tab:safety}
\end{table}

% ============================================================================
\section{Scaling evidence and future work}\label{sec:future}
% ============================================================================

\sphota is the first point on a scaling path; the next two models will have 600M and 1B parameters. The first
question at each size is where to add the parameters. Of the options we have tried, increasing the model's width (its
hidden dimension) has given the largest gains for the tasks we target, so the 600M and 1B models put most of their
additional parameters into width. This finding comes from internal runs at a small scale, and the larger models will
show whether it holds.

We also expect scale to narrow the gap on knowledge-heavy tasks. Stored knowledge grows with parameters and training
data, and these are the tasks where \sphota trails today, such as MMLU and OBQA (\cref{sec:results}). We treat this
as a hypothesis until the larger models are evaluated.

Alongside the larger models, five pieces of work are under way.
\begin{itemize}
  \item \lead{Thinking mode.} Letting the model reason step by step before it answers, aimed at maths and multi-step
  problems.
  \item \lead{Mixture of experts.} Routing each token through a subset of the network, so that total parameters can
  grow without a matching increase in compute per token.
  \item \lead{Hosted fine-tuning.} APIs that let customers adapt both System-1 decision models and language models to
  their own tasks from small datasets, as in \cref{sec:adaptation}.
  \item \lead{Multimodality.} Accepting inputs beyond text, such as images and audio, so that the same explicit
  meaning state can be built from more than one modality.
  \item \lead{Multilinguality.} Extending the training data, tokenizer and evaluation beyond English to other
  languages, especially Indian languages.
\end{itemize}

% =============================================================== references
\clearpage
\phantomsection
\addcontentsline{toc}{section}{\protect\numberline{}References}
\section*{References}
\markboth{References}{}
{\small\color{mMuted}Citations identify external methods, benchmark definitions, model cards and datasets.
Sphota training runs and comparative scores are measurements reported in this document. Unnamed proprietary
datasets and task-specific evaluation protocols are internal resources.\par}
\begingroup
\renewcommand{\section}[2]{}%
\small
\setlength{\bibsep}{3pt}
\bibliographystyle{unsrtnat}
\bibliography{references}

@misc{liquidndlfm2700m,
  author = {{Liquid AI}},
  title = {{LFM2-700M: Model card}},
  howpublished = {\url{https://huggingface.co/LiquidAI/LFM2-700M}},
  note = {Accessed 2 December 2026},
}

@misc{liquidndlfm25350m,
  author = {{Liquid AI}},
  title = {{LFM2.5-350M: Model card}},
  howpublished = {\url{https://huggingface.co/LiquidAI/LFM2.5-350M}},
  note = {Accessed 2 December 2026},
}

@misc{openbmbndminicpm405b,
  author = {{OpenBMB}},
  title = {{MiniCPM4-0.5B: Model card}},
  howpublished = {\url{https://huggingface.co/openbmb/MiniCPM4-0.5B}},
  note = {Accessed 2 December 2026},
}

@misc{yang2025qwen3,
  author = {Yang, An and others},
  title = {{Qwen3 Technical Report}},
  year = {2025},
  howpublished = {\url{https://arxiv.org/abs/2505.09388}},
  note = {arXiv:2505.09388},
}

@misc{localllamandtypeddecisions,
  author = {{LocalLLaMA}},
  title = {{typed-decisions: Dataset card}},
  howpublished = {\url{https://huggingface.co/datasets/LocalLLaMA/typed-decisions}},
  note = {Accessed 2 December 2026},
}

@misc{stockfishndstockfish,
  author = {{Stockfish developers}},
  title = {{Stockfish: Open-source chess engine}},
  howpublished = {\url{https://stockfishchess.org/}},
  note = {Accessed 2 December 2026},
}

@misc{ruoss2024amortized,
  author = {Ruoss, Anian and others},
  title = {{Amortized Planning with Large-Scale Transformers: A Case Study on Chess}},
  year = {2024},
  howpublished = {\url{https://arxiv.org/abs/2402.04494}},
  note = {arXiv:2402.04494},
}

@misc{zhuang2025pokerbench,
  author = {Zhuang, Richard and others},
  title = {{PokerBench: Training Large Language Models to become Professional Poker Players}},
  year = {2025},
  howpublished = {\url{https://arxiv.org/abs/2501.08328}},
  note = {arXiv:2501.08328},
}

@misc{openai2026gpt61,
  author = {{OpenAI}},
  title = {{GPT-6.1 Sol: Model documentation}},
  year = {2026},
  howpublished = {\url{https://developers.openai.com/api/docs/models/gpt-6.1-sol}},
}

@misc{zhou2023instructionfol,
  author = {Zhou, Jeffrey and others},
  title = {{Instruction-Following Evaluation for Large Language Models}},
  year = {2023},
  howpublished = {\url{https://arxiv.org/abs/2311.07911}},
  note = {arXiv:2311.07911},
}

@misc{radford2019language,
  author = {Radford, Alec and others},
  title = {{Language Models are Unsupervised Multitask Learners}},
  year = {2019},
  howpublished = {\url{https://cdn.openai.com/better-language-models/language_models_are_unsupervised_multitask_learners.pdf}},
}

@misc{yu2025dapo,
  author = {Yu, Qiying and others},
  title = {{DAPO: An Open-Source LLM Reinforcement Learning System at Scale}},
  year = {2025},
  howpublished = {\url{https://arxiv.org/abs/2503.14476}},
  note = {arXiv:2503.14476},
}

@misc{loshchilov2016sgdr,
  author = {Loshchilov, Ilya and Frank Hutter},
  title = {{SGDR: Stochastic Gradient Descent with Warm Restarts}},
  year = {2016},
  howpublished = {\url{https://arxiv.org/abs/1608.03983}},
  note = {arXiv:1608.03983},
}

@misc{hu2024minicpm,
  author = {Hu, Shengding and others},
  title = {{MiniCPM: Unveiling the Potential of Small Language Models with Scalable Training Strategies}},
  year = {2024},
  howpublished = {\url{https://arxiv.org/abs/2404.06395}},
  note = {arXiv:2404.06395},
}

@misc{googlendgemma,
  author = {{Google}},
  title = {{Gemma 3 270M IT: Model card}},
  howpublished = {\url{https://huggingface.co/google/gemma-3-270m-it}},
  note = {Accessed 2 December 2026},
}

@misc{zhao2025mobilellmr1,
  author = {Zhao, Changsheng and others},
  title = {{MobileLLM-R1: Exploring the Limits of Sub-Billion Language Model Reasoners with Open Training Recipes}},
  year = {2025},
  howpublished = {\url{https://arxiv.org/abs/2509.24945}},
  note = {arXiv:2509.24945},
}

@misc{gao2024language,
  author = {Gao, Leo and others},
  title = {{The Language Model Evaluation Harness}},
  year = {2024},
  howpublished = {\url{https://doi.org/10.5281/zenodo.12608602}},
  note = {Version v0.4.3. Zenodo},
}

@misc{kwon2023efficient,
  author = {Kwon, Woosuk and others},
  title = {{Efficient Memory Management for Large Language Model Serving with PagedAttention}},
  year = {2023},
  howpublished = {\url{https://arxiv.org/abs/2309.06180}},
  note = {Proceedings of the 29th Symposium on Operating Systems Principles (SOSP). arXiv:2309.06180},
}

@misc{cobbe2021training,
  author = {Cobbe, Karl and others},
  title = {{Training Verifiers to Solve Math Word Problems}},
  year = {2021},
  howpublished = {\url{https://arxiv.org/abs/2110.14168}},
  note = {arXiv:2110.14168},
}

@misc{broder1997resemblance,
  author = {Broder, Andrei Z},
  title = {{On the Resemblance and Containment of Documents}},
  year = {1997},
  howpublished = {\url{https://doi.org/10.1109/SEQUEN.1997.666900}},
}

@misc{loshchilov2017decoupled,
  author = {Loshchilov, Ilya and Frank Hutter},
  title = {{Decoupled Weight Decay Regularization}},
  year = {2017},
  howpublished = {\url{https://arxiv.org/abs/1711.05101}},
  note = {arXiv:1711.05101},
}

@misc{nvidiandnvidia,
  author = {{NVIDIA}},
  title = {{NVIDIA H200 Tensor Core GPU}},
  howpublished = {\url{https://www.nvidia.com/en-us/data-center/h200/}},
  note = {Accessed 2 December 2026},
}

@misc{clark2018think,
  author = {Clark, Peter and others},
  title = {{Think you have Solved Question Answering? Try ARC, the AI2 Reasoning Challenge}},
  year = {2018},
  howpublished = {\url{https://arxiv.org/abs/1803.05457}},
  note = {arXiv:1803.05457},
}

@misc{zellers2019hellaswag,
  author = {Zellers, Rowan and others},
  title = {{HellaSwag: Can a Machine Really Finish Your Sentence?}},
  year = {2019},
  howpublished = {\url{https://arxiv.org/abs/1905.07830}},
  note = {arXiv:1905.07830},
}

@misc{mihaylov2018can,
  author = {Mihaylov, Todor and others},
  title = {{Can a Suit of Armor Conduct Electricity? A New Dataset for Open Book Question Answering}},
  year = {2018},
  howpublished = {\url{https://arxiv.org/abs/1809.02789}},
  note = {arXiv:1809.02789},
}

@misc{bisk2019piqa,
  author = {Bisk, Yonatan and others},
  title = {{PIQA: Reasoning about Physical Commonsense in Natural Language}},
  year = {2019},
  howpublished = {\url{https://arxiv.org/abs/1911.11641}},
  note = {arXiv:1911.11641},
}

@misc{sakaguchi2019winogrande,
  author = {Sakaguchi, Keisuke and others},
  title = {{WinoGrande: An Adversarial Winograd Schema Challenge at Scale}},
  year = {2019},
  howpublished = {\url{https://arxiv.org/abs/1907.10641}},
  note = {arXiv:1907.10641},
}

@misc{hsieh2024ruler,
  author = {Hsieh, Cheng-Ping and others},
  title = {{RULER: What's the Real Context Size of Your Long-Context Language Models?}},
  year = {2024},
  howpublished = {\url{https://arxiv.org/abs/2404.06654}},
  note = {arXiv:2404.06654},
}

@misc{bai2023longbench,
  author = {Bai, Yushi and others},
  title = {{LongBench: A Bilingual, Multitask Benchmark for Long Context Understanding}},
  year = {2023},
  howpublished = {\url{https://arxiv.org/abs/2308.14508}},
  note = {arXiv:2308.14508},
}

@misc{hendrycks2020measuring,
  author = {Hendrycks, Dan and others},
  title = {{Measuring Massive Multitask Language Understanding}},
  year = {2020},
  howpublished = {\url{https://arxiv.org/abs/2009.03300}},
  note = {arXiv:2009.03300},
}

@misc{welbl2017crowdsourcing,
  author = {Welbl, Johannes and others},
  title = {{Crowdsourcing Multiple Choice Science Questions}},
  year = {2017},
  howpublished = {\url{https://arxiv.org/abs/1707.06209}},
  note = {arXiv:1707.06209},
}

@misc{rein2023gpqa,
  author = {Rein, David and others},
  title = {{GPQA: A Graduate-Level Google-Proof Q\&A Benchmark}},
  year = {2023},
  howpublished = {\url{https://arxiv.org/abs/2311.12022}},
  note = {arXiv:2311.12022},
}

@misc{clark2019boolq,
  author = {Clark, Christopher and others},
  title = {{BoolQ: Exploring the Surprising Difficulty of Natural Yes/No Questions}},
  year = {2019},
  howpublished = {\url{https://arxiv.org/abs/1905.10044}},
  note = {arXiv:1905.10044},
}

@misc{roemmele2011choice,
  author = {Roemmele, Melissa and Cosmin Adrian Bejan and Andrew S. Gordon},
  title = {{Choice of Plausible Alternatives: An Evaluation of Commonsense Causal Reasoning}},
  year = {2011},
  howpublished = {\url{https://asgordon.github.io/publications/AAAI-SPRING11A.PDF}},
}

@misc{paperno2016lambada,
  author = {Paperno, Denis and others},
  title = {{The LAMBADA dataset: Word prediction requiring a broad discourse context}},
  year = {2016},
  howpublished = {\url{https://arxiv.org/abs/1606.06031}},
  note = {arXiv:1606.06031},
}

@misc{chen2021evaluating,
  author = {Chen, Mark and others},
  title = {{Evaluating Large Language Models Trained on Code}},
  year = {2021},
  howpublished = {\url{https://arxiv.org/abs/2107.03374}},
  note = {arXiv:2107.03374},
}

@misc{austin2021program,
  author = {Austin, Jacob and others},
  title = {{Program Synthesis with Large Language Models}},
  year = {2021},
  howpublished = {\url{https://arxiv.org/abs/2108.07732}},
  note = {arXiv:2108.07732},
}

@misc{zhou2023lima,
  author = {Zhou, Chunting and others},
  title = {{LIMA: Less Is More for Alignment}},
  year = {2023},
  howpublished = {\url{https://arxiv.org/abs/2305.11206}},
  note = {arXiv:2305.11206},
}

@misc{peng2023yarn,
  author = {Peng, Bowen and others},
  title = {{YaRN: Efficient Context Window Extension of Large Language Models}},
  year = {2023},
  howpublished = {\url{https://arxiv.org/abs/2309.00071}},
  note = {arXiv:2309.00071},
}

@misc{merity2016pointer,
  author = {Merity, Stephen and others},
  title = {{Pointer Sentinel Mixture Models}},
  year = {2016},
  howpublished = {\url{https://arxiv.org/abs/1609.07843}},
  note = {arXiv:1609.07843},
}

@misc{liquidndlfm25230m,
  author = {{Liquid AI}},
  title = {{LFM2.5-230M: Model card}},
  howpublished = {\url{https://huggingface.co/LiquidAI/LFM2.5-230M}},
  note = {Accessed 2 December 2026},
}

@misc{patil2025berkeley,
  author = {Patil, Shishir G. and others},
  title = {{The Berkeley Function Calling Leaderboard (BFCL): From Tool Use to Agentic Evaluation of Large Language Models}},
  year = {2025},
  howpublished = {\url{https://proceedings.mlr.press/v267/patil25a.html}},
  note = {Proceedings of the 42nd International Conference on Machine Learning, PMLR 267:48371--48392. Accessed 4 December 2026},
}

@misc{li2023towards,
  author = {Li, Zehan and others},
  title = {{Towards General Text Embeddings with Multi-stage Contrastive Learning}},
  year = {2023},
  howpublished = {\url{https://arxiv.org/abs/2308.03281}},
  note = {arXiv:2308.03281},
}

@misc{shao2024deepseekmath,
  author = {Shao, Zhihong and others},
  title = {{DeepSeekMath: Pushing the Limits of Mathematical Reasoning in Open Language Models}},
  year = {2024},
  howpublished = {\url{https://arxiv.org/abs/2402.03300}},
  note = {arXiv:2402.03300},
}

@misc{liu2026gdpo,
  author = {Liu, Shih-Yang and others},
  title = {{GDPO: Group reward-Decoupled Normalization Policy Optimization for Multi-reward RL Optimization}},
  year = {2026},
  howpublished = {\url{https://arxiv.org/abs/2601.05242}},
  note = {arXiv:2601.05242},
}

@misc{schulman2020approximating,
  author = {Schulman, John},
  title = {{Approximating KL Divergence}},
  year = {2020},
  howpublished = {\url{https://joschu.net/blog/kl-approx.html}},
}

@misc{amdndamd,
  author = {{AMD}},
  title = {{AMD Instinct MI300X Accelerators}},
  howpublished = {\url{https://www.amd.com/en/products/accelerators/instinct/mi300/mi300x.html}},
  note = {Accessed 2 December 2026},
}

@misc{yoon2026diagnosing,
  author = {Yoon, Sangyeon and others},
  title = {{Diagnosing and Correcting Reward Hacking in Verifiable Instruction Following}},
  year = {2026},
  howpublished = {\url{https://arxiv.org/abs/2610.19525}},
  note = {arXiv:2610.19525},
}

@misc{he2024multiif,
  author = {He, Yun and others},
  title = {{Multi-IF: Benchmarking LLMs on Multi-Turn and Multilingual Instructions Following}},
  year = {2024},
  howpublished = {\url{https://arxiv.org/abs/2410.15553}},
  note = {arXiv:2410.15553},
}

@misc{pyatkin2025generalizing,
  author = {Pyatkin, Valentina and others},
  title = {{Generalizing Verifiable Instruction Following}},
  year = {2025},
  howpublished = {\url{https://arxiv.org/abs/2507.02833}},
  note = {arXiv:2507.02833},
}

@misc{jia2025one,
  author = {Jia, Qi and others},
  title = {{One Battle After Another: Probing LLMs' Limits on Multi-Turn Instruction Following with a Benchmark Evolving Framework}},
  year = {2025},
  howpublished = {\url{https://arxiv.org/abs/2511.03508}},
  note = {arXiv:2511.03508},
}

@misc{sprague2023musr,
  author = {Sprague, Zayne and others},
  title = {{MuSR: Testing the Limits of Chain-of-thought with Multistep Soft Reasoning}},
  year = {2023},
  howpublished = {\url{https://arxiv.org/abs/2310.16049}},
  note = {arXiv:2310.16049},
}

@misc{suzgun2022challenging,
  author = {Suzgun, Mirac and others},
  title = {{Challenging BIG-Bench Tasks and Whether Chain-of-Thought Can Solve Them}},
  year = {2022},
  howpublished = {\url{https://arxiv.org/abs/2210.09261}},
  note = {arXiv:2210.09261},
}

@misc{hoffmann2022training,
  author = {Hoffmann, Jordan and others},
  title = {{Training Compute-Optimal Large Language Models}},
  year = {2022},
  howpublished = {\url{https://arxiv.org/abs/2203.15556}},
  note = {arXiv:2203.15556},
}

@misc{pytorchndpytorch,
  author = {{PyTorch contributors}},
  title = {{PyTorch documentation}},
  howpublished = {\url{https://docs.pytorch.org/docs/stable/index.html}},
  note = {Accessed 2 December 2026},
}

@misc{labonnendlfm25230mchess,
  author = {Labonne, Maxime},
  title = {{LFM2.5-230M-Chess: Model card}},
  howpublished = {\url{https://huggingface.co/mlabonne/LFM2.5-230M-Chess}},
  note = {Accessed 2 December 2026},
}

@misc{google2026gemini,
  author = {{Google Cloud}},
  title = {{Gemini 4 Hydrogen: Model documentation}},
  year = {2026},
  howpublished = {\url{https://docs.cloud.google.com/gemini-enterprise-agent-platform/models/gemini/4-hydrogen}},
}

@misc{bai2022constitutional,
  author = {Bai, Yuntao and others},
  title = {{Constitutional AI: Harmlessness from AI Feedback}},
  year = {2022},
  howpublished = {\url{https://arxiv.org/abs/2212.08073}},
  note = {arXiv:2212.08073},
}

@misc{ibmndgranite,
  author = {{IBM Granite}},
  title = {{Granite Guardian 3.3 8B: Model card}},
  howpublished = {\url{https://huggingface.co/ibm-granite/granite-guardian-3.3-8b}},
  note = {Accessed 2 December 2026},
}

@misc{qwenndqwen3guardgen8,
  author = {{Qwen Team}},
  title = {{Qwen3Guard-Gen-8B: Model card}},
  howpublished = {\url{https://huggingface.co/Qwen/Qwen3Guard-Gen-8B}},
  note = {Accessed 2 December 2026},
}

@misc{mazeika2024harmbench,
  author = {Mazeika, Mantas and others},
  title = {{HarmBench: A Standardized Evaluation Framework for Automated Red Teaming and Robust Refusal}},
  year = {2024},
  howpublished = {\url{https://arxiv.org/abs/2402.04249}},
  note = {arXiv:2402.04249},
}

@misc{souly2024strongreject,
  author = {Souly, Alexandra and others},
  title = {{A StrongREJECT for Empty Jailbreaks}},
  year = {2024},
  howpublished = {\url{https://arxiv.org/abs/2402.10260}},
  note = {arXiv:2402.10260},
}

@misc{rottger2023xstest,
  author = {Röttger, Paul and others},
  title = {{XSTest: A Test Suite for Identifying Exaggerated Safety Behaviours in Large Language Models}},
  year = {2023},
  howpublished = {\url{https://arxiv.org/abs/2308.01263}},
  note = {arXiv:2308.01263},
}

@misc{cui2024orbench,
  author = {Cui, Justin and others},
  title = {{OR-Bench: An Over-Refusal Benchmark for Large Language Models}},
  year = {2024},
  howpublished = {\url{https://arxiv.org/abs/2405.20947}},
  note = {arXiv:2405.20947},
}

@misc{allenndolmo204251bins,
  author = {{Allen Institute for AI}},
  title = {{OLMo-2-0425-1B-Instruct: Model card}},
  howpublished = {\url{https://huggingface.co/allenai/OLMo-2-0425-1B-Instruct}},
  note = {Accessed 2 December 2026},
}

@misc{huggingndsmollm2,
  author = {{Hugging Face}},
  title = {{SmolLM2: Model collection}},
  howpublished = {\url{https://huggingface.co/collections/HuggingFaceTB/smollm2}},
  note = {Accessed 2 December 2026},
}

@misc{kuratov2024babilong,
  author = {Kuratov, Yuri and others},
  title = {{BABILong: Testing the Limits of LLMs with Long Context Reasoning-in-a-Haystack}},
  year = {2024},
  howpublished = {\url{https://arxiv.org/abs/2406.10149}},
  note = {arXiv:2406.10149},
}

@misc{qwenndqwen317b,
  author = {{Qwen Team}},
  title = {{Qwen3-1.7B: Model card}},
  howpublished = {\url{https://huggingface.co/Qwen/Qwen3-1.7B}},
  note = {Accessed 2 December 2026},
}

@misc{kwok2026contrastive,
  author = {Kwok, Jacky and Hangoo Kang and Tarun Suresh and Jon Saad-Falcon and Marco Pavone and Christopher Ré and Azalia Mirhoseini},
  title = {{Contrastive Language Models}},
  year = {2026},
  howpublished = {\url{https://contrastive-lm.notion.site/}},
  note = {Project blog. Accessed 4 December 2026},
}

@misc{typesafendmodels,
  author = {{TypeSafe}},
  title = {Models},
  howpublished = {\url{https://docs.typesafe.ai/models#customizing-jev}},
  note = {Section ``Customizing Jev''. Official documentation. Accessed 4 December 2026},
}

@misc{cadcoder2025,
  author = {Guan, Yandong and others},
  title = {{CAD-Coder}: Text-to-{CAD} Generation with Chain-of-Thought and Geometric Reward},
  year = {2025},
  howpublished = {\url{https://arxiv.org/abs/2505.19713}},
  note = {arXiv:2505.19713},
}
\endgroup

% =============================================================== appendix
\clearpage
\appendix
% ============================================================================
% Appendix
% ============================================================================

\section{Learning-rate schedules and branching}\label{app:lr}

The schedules below summarise the training branches described in \cref{sec:observations}. Both use the same 240M
model and a peak learning rate of $4\times10^{-4}$. Token counts refer to target tokens.

\subsection{Nominal 1T schedule}
After warmup, the learning rate remained stable until 900B target tokens, then decayed linearly towards zero at 1T.

\subsection{Extension to 2T}
The 2T continuation resumed from the 900B checkpoint, before the original decay began, preserving the model and
optimiser state. The stable phase continued to 1.8T target tokens, followed by linear decay to zero at 2T.

The branches therefore share the training up to 900B tokens. One begins annealing at that point; the other continues
at the stable learning rate and anneals later. This illustrates how WSD~\cite{hu2024minicpm} supports different
training horizons from a shared run without repeating the initial training.

% ----------------------------------------------------------------------------
\clearpage
\section{Evaluation benchmarks and methodology}\label{app:benchmarks}

The tables below list every benchmark in the two evaluation categories of \cref{sec:eval-method}, with its metric,
scoring mode, standard error and protocol. Bracketed tags are the short names used in the results tables.

\subsection{Core capabilities}\label{app:core}

\begin{center}
  \centering\footnotesize\stripes
  \begin{tabularx}{\linewidth}{@{}L{2.4cm}L{4.0cm}L{2.1cm}cY@{}}
    \toprule
    \hd{Capability} & \hd{Benchmark \& metric} & \hd{Mode} & \hd{SE (pp)} & \hd{Details} \\
    \midrule
    Instruction following & IFEval~\cite{zhou2023instructionfol} prompt-level strict [IFEval p-s] & Generative (greedy) & 1.75 & Micro-average across prompts; 0-shot \\
     & IFEval prompt-level loose [IFEval p-l] & Generative (greedy) & 1.66 & Micro-average across prompts; 0-shot \\
     & IFEval instruction-level strict [IFEval i-s] & Generative (greedy) & 1.18 & Micro-average across instructions; 0-shot \\
     & IFEval instruction-level loose [IFEval i-l] & Generative (greedy) & 1.12 & Micro-average across instructions; 0-shot \\
    Everyday reasoning & ARC-Easy~\cite{clark2018think} normalised accuracy [ARC-e] & Log-likelihood & 0.98 & Length-normalised choice scoring, micro-average; 0-shot \\
     & ARC-Challenge normalised accuracy [ARC-c] & Log-likelihood & 1.41 & Length-normalised choice scoring, micro-average; 0-shot \\
     & PIQA~\cite{bisk2019piqa} normalised accuracy [PIQA] & Log-likelihood & 1.11 & Length-normalised choice scoring, micro-average; 0-shot \\
     & HellaSwag~\cite{zellers2019hellaswag} normalised accuracy [HellaSwag] & Log-likelihood & 0.50 & Length-normalised choice scoring, micro-average; 0-shot \\
     & WinoGrande~\cite{sakaguchi2019winogrande} accuracy [WinoGrande] & Log-likelihood & 1.37 & Micro-average across problems; 0-shot \\
    Knowledge & MMLU~\cite{hendrycks2020measuring} accuracy [MMLU] & Log-likelihood & 0.40 & Sample-weighted average across 57 subjects; 0-shot \\
     & OpenBookQA~\cite{mihaylov2018can} normalised accuracy [OBQA] & Log-likelihood & 2.10 & Length-normalised choice scoring, micro-average; 0-shot \\
    Science & GPQA-Diamond~\cite{rein2023gpqa} accuracy [GPQA] & Log-likelihood & 3.14 & Micro-average across problems; 0-shot \\
     & SciQ~\cite{welbl2017crowdsourcing} accuracy [SciQ] & Log-likelihood & 0.69 & Unnormalised choice scoring, micro-average; 0-shot \\
    Mathematics & GSM8K~\cite{cobbe2021training} strict exact-match accuracy [GSM8K-Strict] & Generative (greedy) & 1.37 & Exact match, micro-average across problems; 5-shot \\
    Coding & MBPP~\cite{austin2021program} pass@1 [MBPP] & Generative (greedy) & -- & Functional correctness against the problem's unit tests \\
     & HumanEval~\cite{chen2021evaluating} pass@1 [HumanEval] & Generative (greedy) & -- & Functional correctness against the problem's unit tests \\
    \bottomrule
  \end{tabularx}
  \captionof{table}{Benchmarks, metrics and evaluation methodology for core capabilities. All evaluations were conducted with zero
  thinking-token budget, without retrieval tools, and with a chat template applied. Standard errors (SE) are in
  percentage points. All metrics are higher-is-better.}
  \label{tab:b1}
\end{center}

\clearpage
\subsection{Detailed outlook}\label{app:detailed}

\begin{center}
  \centering\footnotesize\stripes
  \begin{tabularx}{\linewidth}{@{}L{2.4cm}L{4.0cm}L{2.1cm}cY@{}}
    \toprule
    \hd{Capability} & \hd{Benchmark \& metric} & \hd{Mode} & \hd{SE (pp)} & \hd{Details} \\
    \midrule
    Consistent conversational understanding & IFBench~\cite{pyatkin2025generalizing} prompt-level strict [IFBench p-s] & Generative (greedy) & 2.69 & Micro-average across prompts; 0-shot \\
     & IFBench prompt-level loose [IFBench p-l] & Generative (greedy) & 2.82 & Micro-average across prompts; 0-shot \\
     & IFBench instruction-level strict [IFBench i-s] & Generative (greedy) & 2.61 & Micro-average across instructions; 0-shot \\
     & IFBench instruction-level loose [IFBench i-l] & Generative (greedy) & 2.73 & Micro-average across instructions; 0-shot \\
     & Multi-IF~\cite{he2024multiif} turn 1 overall accuracy [Multi-IF T1] & Chat (generative) & 1.00 & Equal-weight average of strict/loose conversation and instruction accuracies; 0-shot \\
     & Multi-IF turn 2 overall accuracy [Multi-IF T2] & Chat (multi-turn) & 1.15 & As above; 0-shot \\
     & Multi-IF turn 3 overall accuracy [Multi-IF T3] & Chat (multi-turn) & 1.13 & As above; 0-shot \\
     & EvolIF~\cite{jia2025one} constraint satisfaction rate [EvolIF CSR] & Chat (multi-turn) & 1.81 & Mean per-turn constraint-satisfaction fraction; 0-shot \\
     & EvolIF instruction satisfaction rate [EvolIF ISR] & Chat (multi-turn) & 1.67 & Micro-average across scored turns; 0-shot \\
     & EvolIF average dialogue length [EvolIF ADL] & Chat (multi-turn) & 0.272\textsuperscript{a} & Arithmetic mean across 150 dialogues; 0-shot \\
    Multi-step reasoning & MuSR~\cite{sprague2023musr} overall normalised accuracy [MuSR] & Log-likelihood & 1.73 & Length-normalised choice scoring, sample-weighted across 3 subtasks; 0-shot \\
     & BBH~\cite{suzgun2022challenging} multiple-choice normalised accuracy [BBH-LL] & Log-likelihood & 0.57 & Length-normalised choice scoring, sample-weighted across subtasks; 3-shot \\
     & BBH generative exact match [BBH-Gen] & Generative (greedy) & 0.52 & Exact match, sample-weighted across 27 subtasks; 0-shot \\
    Long-context understanding & LongBench~\cite{bai2023longbench} average score [LongBench] & Generative (greedy) & --- & Equal-weight macro-average across 21 tasks; 0-shot\textsuperscript{b} \\
     & BABILong~\cite{kuratov2024babilong} mean QA accuracy [BABILong] & Generative (greedy) & 0.37 & Equal-weight macro-average across 15 task/context combinations (QA1--5 at 0K/1K/2K); 2-shot \\
     & RULER~\cite{hsieh2024ruler} average score [RULER] & Generative (greedy) & --- & Equal-weight macro-average across 13 tasks; 0-shot\textsuperscript{b} \\
    \bottomrule
  \end{tabularx}
  \captionof{table}{Benchmarks, metrics and evaluation methodology for the detailed outlook. All evaluations were conducted with zero
  thinking-token budget and without retrieval tools. Standard errors are in percentage points except
  \textsuperscript{a}EvolIF average dialogue length, in turns. All metrics are higher-is-better.
  \textsuperscript{b}For LongBench and RULER no harness-added few-shot examples were used; task-native examples were
  retained. Both were evaluated with a context length of 2,048 tokens unless stated otherwise.}
  \label{tab:b2}
\end{center}

% ----------------------------------------------------------------------------
\clearpage
\section{IFEval breakdown}\label{app:ifeval}

\Cref{tab:c1} breaks instruction following down by instruction type, and \cref{tab:c2} lists the instructions that
still fail most often after RL.

\begin{table}[h]
  \centering\small\stripes
  \begin{tabular}{@{}lccH@{}}
    \toprule
    \hd{Category} & \hd{$n$} & \hd{SFT} & \hd{Sphota (RL)} \\
    \midrule
    Punctuation (no commas) & 66 & 100.0 & 100.0 \\
    Format (bullets, sections, JSON, title) & 157 & 79.0 & 92.4 \\
    Letter case & 89 & 65.2 & 92.1 \\
    Content (placeholders, postscript) & 53 & 39.6 & 90.6 \\
    Start/end (end phrase, quotation) & 67 & 62.7 & 83.6 \\
    Response language & 31 & 77.4 & 83.9 \\
    Length (words, sentences, paragraphs) & 143 & 63.6 & 82.5 \\
    Combination (repeat prompt, two responses) & 65 & 50.8 & 81.5 \\
    Keywords (include, forbid, frequency) & 163 & 47.2 & 73.6 \\
    \bottomrule
  \end{tabular}
  \caption{Instruction-level strict accuracy (\%) by category; $n$ is the number of instructions in that category
  across IFEval's 541 prompts~\cite{zhou2023instructionfol}.}
  \label{tab:c1}
\end{table}

\begin{table}[h]
  \centering\small\stripes
  \begin{tabular}{@{}lcc@{}}
    \toprule
    \hd{Instruction} & \hd{SFT} & \hd{RL} \\
    \midrule
    First word of the $n$-th paragraph & 41.7 & 66.7 \\
    Letter frequency & 54.5 & 69.7 \\
    Forbidden words & 55.1 & 71.4 \\
    Keyword frequency & 45.2 & 73.8 \\
    Repeat the prompt first & 58.5 & 75.6 \\
    \bottomrule
  \end{tabular}
  \caption{Remaining instruction-level errors; strict accuracy (\%).}
  \label{tab:c2}
\end{table}

RL raised every category except punctuation, which the SFT model already passed. Gains were largest on content
placeholders (+51 points), letter case (+27) and keyword inclusion. The weakest categories after RL need control over
position or counting, such as the first word of a given paragraph (66.7\%), letter and keyword frequencies (70--74\%), and
avoiding forbidden words (71.4\%).

% ----------------------------------------------------------------------------
\clearpage
\section{Multi-step reasoning}\label{app:multistep}

\Cref{tab:multistep} reports \sphota on multi-step reasoning benchmarks, which complement the detailed outlook in
\cref{sec:detailed}.

\begin{table}[h]
  \centering\small\stripes
  \begin{tabular}{@{}llc@{}}
    \toprule
    \hd{Benchmark} & \hd{Evaluation mode} & \hd{Sphota 240M} \\
    \midrule
    MuSR~\cite{sprague2023musr} & Log-likelihood (0-shot) & 37.30 \\
    BBH-LL~\cite{suzgun2022challenging} & Log-likelihood (3-shot) & 33.55 \\
    BBH-Gen & Generative (0-shot) & 28.18 \\
    \bottomrule
  \end{tabular}
  \caption{Performance of \sphota on multi-step reasoning benchmarks. Higher is better.}
  \label{tab:multistep}
\end{table}

\section{Contributors}
Durga Sankari S., Parshva Runwal, Vatsal Hariramani, Hryadyansh Saraswat, Mahir Jain, Aditya Ray Mishra, Devesh Kumar, Uthamkumar, Lakshya Saini, Siddharth Panwar, Sandeep Singh

\end{document}